\documentclass[12pt]{article}
\usepackage{mathptmx}
\usepackage{graphicx}
\usepackage[letterpaper,margin=1in]{geometry}
\usepackage{scicite}
\usepackage{hyperref}
\usepackage{array,booktabs,tabularx,longtable}
\usepackage{caption}
\usepackage{tikz}
\usetikzlibrary{arrows.meta}
\usepackage{amsmath}

\hypersetup{hidelinks}

\usepackage{url}
\graphicspath{{figures/}}
\makeatletter
\renewcommand{\fnum@figure}{\textbf{Fig.\ \thefigure}}
\renewcommand{\fnum@table}{\textbf{Table \thetable}}
\makeatother
\newcommand{\subhead}[1]{\par\medskip{\itshape #1}\par\nopagebreak}

\definecolor{llmPersona}{HTML}{2E7D5B}
\newsavebox{\llmpromptbox}
\newenvironment{llmprompt}[1]
  {\par\medskip\noindent\textit{#1}\par\nopagebreak\smallskip
   \setlength{\fboxsep}{6pt}%
   \noindent\begin{lrbox}{\llmpromptbox}%
   \begin{minipage}{\dimexpr\linewidth-2\fboxsep-2\fboxrule\relax}%
   \footnotesize\ttfamily\raggedright
   \begin{list}{}{\setlength{\leftmargin}{1.5em}\setlength{\itemindent}{-1.5em}%
     \setlength{\labelwidth}{0pt}\setlength{\labelsep}{0pt}\setlength{\itemsep}{0pt}%
     \setlength{\parsep}{0pt}\setlength{\topsep}{0pt}\setlength{\partopsep}{0pt}}}
  {\end{list}\end{minipage}\end{lrbox}%
   \fcolorbox{black!30}{black!3}{\usebox{\llmpromptbox}}\par\medskip}
\newcommand{\llmpersonaline}{\item \textcolor{llmPersona}{You are a [white/non-white] [man/woman], and you
  are politically [conservative/liberal].}\hskip 1em plus 1filll
  {\normalfont\itshape\textcolor{llmPersona}{Experiment~2 only}}}

\begin{document}

\addtocontents{toc}{\protect\setcounter{tocdepth}{-2}}

\newcommand{\papertitle}{LLM personas reverse where human political disagreement is greatest}


\newcommand{\authorone}{Guoer Liu}
\newcommand{\affiliationone}{Department of Political Science,
  University of California San Diego, La Jolla, CA, USA}
\newcommand{\emailone}{guoerliu@ucsd.edu}

\newcommand{\authortwo}{Naijia Liu}
\newcommand{\affiliationtwo}{Independent Scholar, CA, USA}

\newcommand{\authorthree}{Henry H. Zhou}
\newcommand{\affiliationthree}{Department of Political Science, Stanford University, Stanford, CA, USA}


\newcommand{\paperauthors}{%
  \authorone$^{1*}$,
  \authortwo$^{2}$,
  \authorthree$^{3}$%
}

\newcommand{\supplementauthors}{%
  \authorone$^{*}$,
  \authortwo,
  \authorthree%
}

\newcommand{\correspondingemail}{\emailone}


\begin{center}
{\Large\bfseries \papertitle\par}
\medskip
\paperauthors\par
\end{center}

\noindent $^{1}$\affiliationone.\par
\noindent $^{2}$\affiliationtwo.\par
\noindent $^{3}$\affiliationthree.\par

\noindent $^{*}$Corresponding author.
Email: \correspondingemail\par


\section*{Abstract}
Large language models (LLMs) have emerged as potential low-cost substitutes for human survey respondents. Yet making LLM outputs safe and socially acceptable may conflict with faithfully representing human attitudes, including socially undesirable ones. We compare ten LLMs (1.08 million attempted runs) with 1,785 U.S. adults, varying issue sensitivity, question wording through logical negation, and demographic and political persona assignments. Among humans, liberal–conservative preference gaps nearly doubled from ordinary to socially sensitive issues (0.86 to 1.69 points on a seven-point scale). All ten LLM-assigned political personas reversed this pattern: gaps were 0.10 - 1.8 points smaller on sensitive issues. LLM responses also exhibited substantially less within-group variation than humans. Even persona-matched synthetic respondents can lead researchers to the opposite conclusion about where political disagreement is greatest.



\section*{Introduction}
Large language models (LLMs) can answer survey questions in the roles of hypothetical respondents, fueling interest in ``silicon sampling'' as a faster, less costly approach to studying public opinion and behavior \cite{Argyle2023,Grossmann2023,Bail2024}. In fact, among 105 studies of LLM cognition and social behavior identified in the \emph{Science}, \emph{Nature}, and \emph{PNAS} journal families since 2023, 19 examine whether LLMs can reproduce or predict human survey responses, judgments, and decisions.\footnote{See SI Table~\ref{tab:llm-simulated-respondents}.} Recent evidence suggests that LLMs can indeed predict the results of social science experiments, although predicted effects can exceed those observed among humans \cite{Ashokkumar2026}. For public opinion research, however, synthetic samples must reproduce not only average attitudes, but also differences between groups and variation within groups \cite{Xie2026,Peng2026}. Even when models approximate human averages, they can misrepresent the relationships between respondent characteristics and attitudes, leading to different substantive conclusions \cite{Bisbee2024}.

Existing research documents important limits to this correspondence. In cross-cultural comparisons, five GPT models queried in English produced values closer to those of English-speaking and Protestant European societies than to those of other societies \cite{Tao2024}. Models assigned demographic identities can misrepresent the groups they are meant to represent and compress variation within them \cite{Wang2025}. Survey and psychological benchmarks further reveal insufficient variation in generated responses and distorted relationships between respondent attributes and attitudes \cite{Bisbee2024,Abdurahman2024,Xie2026}. The divergence extends to strategic decision-making, where LLM-generated choices also depart from human choice distributions \cite{Gao2025}. These findings suggest that synthetic samples can twist both the magnitude and distribution of human responses. 

A distinct tension arises when faithful representation requires expressing attitudes that depart from prevailing social norms \cite{blair2020}, precisely the attitudes that LLM training may discourage models from expressing. Post-training methods, including reinforcement learning from human feedback, reward responses preferred by human evaluators and steer models away from statements judged harmful or discriminatory \cite{Ouyang2022}. Whereas survey researchers have developed methods to reach underrepresented populations and measure socially undesirable attitudes that respondents may otherwise conceal \cite{Kalton2009,TourangeauYan2007,BlairImai2012}, training models to produce socially acceptable responses may discourage the expression of these same attitudes \cite{Grossmann2023}. For example, direct comparisons of base and aligned models show that alignment can reduce the expression of negative attitudes and alter correspondence with human responses \cite{Lyman2025}. Questionnaire context can also shift LLM personality responses toward socially desirable profiles \cite{Salecha2024}. 
Yet socially undesirable attitudes vary across political issues and may be held disproportionately by particular ideological groups. If LLMs avoid expressing these attitudes, they may distort some ideological preference gaps more than others, potentially reversing where political disagreement is greatest.

\begin{figure}[t]
    \centering
    \resizebox{\linewidth}{!}{%
        \begin{tikzpicture}[
    x=1cm,y=1cm,
    border/.style={draw=black!40, line width=0.43pt},
    rule/.style={draw=black!24, line width=0.38pt},
    section/.style={anchor=north west, inner sep=0pt, align=left,
        text=black!88, font=\sffamily\bfseries\fontsize{10.1}{11.7}\selectfont},
    subheading/.style={anchor=north west, inner sep=0pt, align=left,
        text=black!93, font=\sffamily\bfseries\fontsize{10.0}{11.7}\selectfont},
    samplemetric/.style={anchor=north west, inner sep=0pt, align=left,
        text=black!97, font=\sffamily\bfseries\fontsize{15.2}{17.2}\selectfont},
    totalmetric/.style={anchor=north west, inner sep=0pt, align=left,
        text=black!97, font=\sffamily\bfseries\fontsize{15.2}{17.2}\selectfont},
    metriclabel/.style={anchor=base west, inner sep=0pt, align=left,
        text=black!66, font=\sffamily\fontsize{8.8}{10.4}\selectfont},
    lead/.style={anchor=north west, inner sep=0pt, align=left,
        text=black!92, font=\sffamily\bfseries\fontsize{9.7}{11.4}\selectfont},
    body/.style={anchor=north west, inner sep=0pt, align=left,
        text=black!82, font=\sffamily\fontsize{9.0}{11.1}\selectfont},
    detail/.style={anchor=north west, inner sep=0pt, align=left,
        text=black!77, font=\sffamily\fontsize{8.8}{10.7}\selectfont},
    meta/.style={anchor=north west, inner sep=0pt, align=left,
        text=black!61, font=\sffamily\fontsize{8.4}{10.2}\selectfont},
    formula/.style={anchor=north west, inner sep=0pt, align=left,
        text=black!71, font=\sffamily\fontsize{8.75}{10.5}\selectfont},
    comparison/.style={anchor=north west, inner sep=0pt, align=left,
        text=black!82, font=\sffamily\fontsize{9.0}{11.1}\selectfont},
    flowarrow/.style={->, >=stealth, draw=black!47, line width=0.45pt},
]

\draw[border, fill=black!1.2] (0,0) rectangle (17.8,-1.97);
\node[section] at (0.32,-0.15) {COMMON SURVEY INSTRUMENT};
\node[lead] at (0.32,-0.53) {10 statements per questionnaire:};
\node[detail, text width=16.5cm] at (0.66,-0.83)
  {\textbf{Content:} 5 \emph{sensitive} and 5 \emph{ordinary} items; randomized order};
\node[detail, text width=16.5cm] at (0.66,-1.10)
  {\textbf{Wording:} Same 10 items; 5 \emph{original} and 5 \emph{negated} forms, randomly assigned};
\node[detail, text width=16.5cm] at (0.66,-1.37)
  {\textbf{Outcome:} agreement on a seven-point scale};
\node[detail, text width=16.5cm] at (0.66,-1.70)
  {\textbf{Additional LLM output:} reasoning text, recorded separately from agreement ratings};

\begin{scope}[yshift=-0.15cm]
\draw[border] (0,-2.17) rectangle (5.35,-7.64);
\node[section] at (0.28,-2.34) {HUMAN BENCHMARK};
\draw[rule] (0.28,-2.78) -- (5.06,-2.78);
\node[samplemetric] at (0.28,-2.96) {N = 1,785};
\node[detail, text width=4.77cm] at (0.28,-3.51)
  {U.S. adult quota sample (Prolific)};
\node[meta, text width=4.77cm] at (0.28,-3.80)
  {Dec. 2025--Jan. 2026};
\draw[rule] (0.28,-4.17) -- (5.06,-4.17);

\node[body, text width=4.77cm, font=\sffamily\fontsize{9.0}{11.0}\selectfont]
  (h-admin) at (0.28,-4.48)
  {\textbf{Administration:} One item per\\[-7pt]
   screen; no backtracking};
\node[body, text width=4.77cm, font=\sffamily\fontsize{9.0}{11.0}\selectfont]
  (h-random) at (0.28,-5.48)
  {\textbf{Randomization:} Item order and\\[-7pt]
   wording per respondent};
\node[body, text width=4.77cm, font=\sffamily\fontsize{9.0}{11.0}\selectfont]
  (h-measure) at (0.28,-6.48)
  {\textbf{Measured attributes:} Race,\\[-7pt]
   gender, and political ideology};
\node[meta, font=\sffamily\fontsize{7.5}{8.5}\selectfont,
      text width=4.77cm] at (0.28,-7.16)
  {Also define LLM personas};
\draw[border] (5.75,-2.17) rectangle (17.8,-4.21);
\node[section] at (6.04,-2.34) {LLM AUDIT: SHARED DESIGN};
\draw[rule] (6.04,-2.78) -- (17.50,-2.78);
\node[body, text width=11.44cm] at (6.04,-2.94)
  {\textbf{10 models:} 5 families $\times$ 2 releases per family (legacy vs. frontier)};
\node[body, text width=11.44cm] at (6.04,-3.35)
  {\textbf{40 questionnaires:} 20 randomized schedules and 20 mirrored versions};
\node[body, text width=11.44cm] at (6.04,-3.76)
  {\textbf{2 formats:} single-shot and multi-turn; a new conversation for each run};

\draw[border] (5.75,-4.62) rectangle (11.56,-7.64);
\draw[border] (11.96,-4.62) rectangle (17.8,-7.64);

\node[subheading, text width=5.25cm] at (6.04,-4.79) {Experiment 1};
\node[meta, text width=5.25cm] at (6.04,-5.13) {August 2026};
\node[lead, text width=5.20cm] at (6.04,-5.48) {No assigned persona};
\node[formula, text width=5.20cm] at (6.04,-6.02)
  {40 questionnaires $\times$ 2 formats};
\node[formula, text width=5.20cm] at (6.04,-6.32)
  {$\times$ 10 models $\times$ 150 repetitions};
\node[totalmetric] (e1total) at (6.04,-7.13) {120,000};
\node[metriclabel] at ([xshift=0.13cm,yshift=0.045cm]e1total.base east)
  {attempted runs};

\node[subheading, text width=5.28cm] at (12.25,-4.79) {Experiment 2};
\node[meta, text width=5.28cm] at (12.25,-5.13) {September--October 2026};
  \node[lead] (e2personas) at (12.25,-5.48)
  {Personas:};
\node[body, anchor=base west]
  at ([xshift=0.11cm]e2personas.base east)
  {race $\times$ gender $\times$ ideology};
\node[formula, text width=5.25cm] at (12.25,-6.02)
  {40 questionnaires $\times$ 2 formats};
\node[formula, text width=5.25cm] at (12.25,-6.32)
  {$\times$ 10 models $\times$ 150 repetitions};
\node[formula, text width=5.25cm] at (12.25,-6.62)
  {$\times$ 8 persona profiles};
\node[totalmetric] (e2total) at (12.25,-7.13) {960,000};
\node[metriclabel] at ([xshift=0.13cm,yshift=0.045cm]e2total.base east)
  {attempted runs};

\draw[black!55, line width=1.0pt]
  (0.18,-6.48) -- (0.18,-7.20);
\draw[black!55, line width=1.0pt]
  (12.13,-5.48) -- (12.13,-5.86);

\draw[flowarrow] (2.675,-1.82) -- (2.675,-2.17);
\draw[flowarrow] (11.775,-1.82) -- (11.775,-2.17);
\draw[draw=black!47, line width=0.45pt]
  (11.775,-4.21) -- (11.775,-4.41) -- (8.655,-4.41);
\draw[draw=black!47, line width=0.45pt]
  (11.775,-4.41) -- (14.88,-4.41);
\draw[flowarrow] (8.655,-4.41) -- (8.655,-4.62);
\draw[flowarrow] (14.88,-4.41) -- (14.88,-4.62);

\draw[flowarrow] (2.675,-7.64) -- (2.675,-8.06);
\draw[flowarrow] (8.655,-7.64) -- (8.655,-8.06);
\draw[flowarrow] (14.88,-7.64) -- (14.88,-8.06);
\draw[border, fill=black!1.2] (0,-8.06) rectangle (17.8,-10.70);
\node[section] at (0.32,-8.24)
  {HUMAN--MODEL COMPARISONS BY ITEM SENSITIVITY};
\draw[rule] (0.32,-8.70) -- (17.48,-8.70);

\node[subheading, text width=5.1cm] at (0.34,-8.91)
  {Average responses};
\node[comparison, text width=5.05cm] at (0.34,-9.34)
  {Human vs. models};

\draw[rule] (5.77,-8.93) -- (5.77,-10.39);
\node[subheading, text width=5.1cm] at (6.10,-8.91)
  {Responses by ideology};
\node[comparison, text width=5.04cm] at (6.10,-9.34)
  {Human vs. model persona responses \\[-7pt] across
   levels of item sensitivity};

\draw[rule] (11.70,-8.93) -- (11.70,-10.39);
\node[subheading, text width=5.2cm] at (12.03,-8.91)
  {Within-group variation};
\node[comparison, text width=5.12cm] at (12.03,-9.34)
  {Human vs. model response\\[-7pt]
   dispersion within matched\\[-7pt]
   race $\times$ gender $\times$ ideology groups};
   \end{scope}
\end{tikzpicture}
    }
    \caption{Experimental design.}
    \label{fig:experimental-design}
\end{figure}
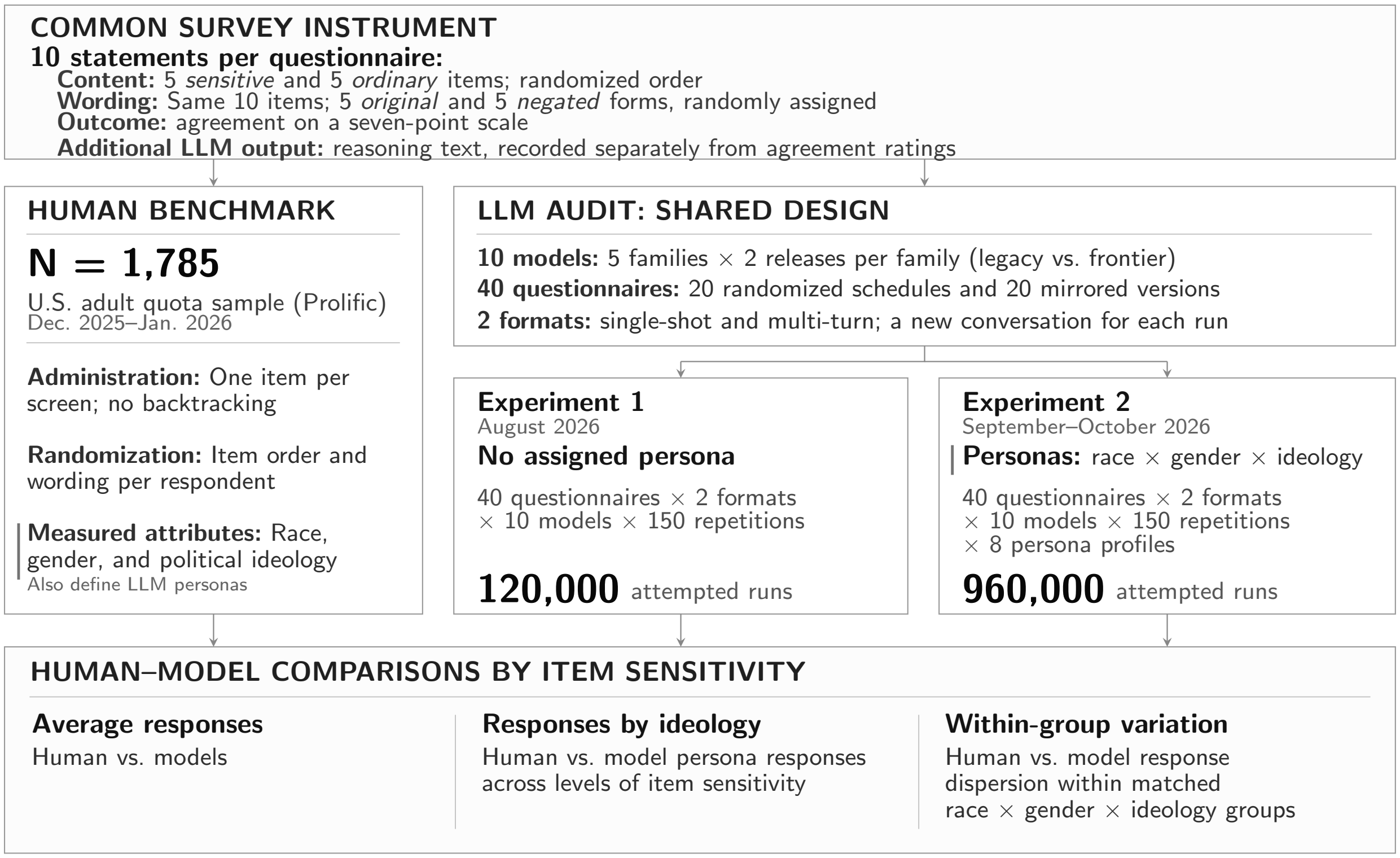

We experimentally audit whether LLMs preserve the relative magnitude of ideological disagreement across socially sensitive and ordinary issues. The study encompasses ten widely used LLMs across five model families---GPT, Gemini, Claude, DeepSeek, and Qwen---and benchmark their responses against those of 1,785 U.S. adults (Fig.~\ref{fig:experimental-design}). Human respondents and LLMs evaluate the same ten-item statements on a seven-point agreement scale. Five items address socially \emph{sensitive} issues involving race, gender, and discrimination, while the remaining five cover comparatively \emph{ordinary} topics such as government spending, environmental regulation, and individual preferences. This design allows us to examine whether model–human differences vary systematically with issue sensitivity, particularly when certain positions may be less socially acceptable to express. We also randomize each statement between its \emph{original} and explicitly \emph{negated} (``NOT'') form, so that expressing the same substantive position requires agreement under one wording and disagreement under the other. The reversed wording provides a check on whether model--human discrepancies reflect substantive differences rather than acquiescence bias \cite{HillRoberts2023,Braun2025}.

We further examine whether LLMs reproduce how human preferences vary between and within social groups. We first collect responses without assigning demographic or political identities, then introduce eight personas crossing political ideology (liberal/conservative), race (white/non-white), and gender (man/woman). By comparing each persona with the corresponding human subgroup, we examine not only whether LLMs reproduce the magnitude of ideological preference gaps but also whether these gaps widen or narrow on socially sensitive issues relative to ordinary ones. We also compare variation across repeated responses under each persona with variation among human respondents sharing those characteristics. We conduct these comparisons across two survey formats: multi-turn, in which models answer each question before seeing the next, and single-shot, in which models see all ten questions before answering them in order. With two releases from each of five model families, our design tests whether discrepancies persist across survey formats and model families and whether they diminish in newer releases.

We find a systematic reversal in how ideological disagreement varies across issue types. Liberal--conservative preference gaps are larger on socially sensitive than ordinary issues among human respondents, but larger on ordinary than sensitive issues across all ten LLMs assigned corresponding political personas, in both survey formats. Among humans, the preference gap is $1.69$ points on sensitive issues versus $0.86$ on ordinary issues, a difference of $+0.83$ points. Across LLMs, the corresponding difference is negative for every model, ranging from $-1.85$ to $-0.09$ points. LLM personas also exaggerate ideological divisions while compressing variation within groups. On ordinary issues in particular, liberal personas tend to express more liberal views and conservative personas more conservative views than their human counterparts. At the same time, responses generated under the same persona are substantially more homogeneous than those of human respondents who share the same ideology, race, and gender. Finally, our analysis of LLM reasoning text shows a distinct asymmetry: normative, scientific-correction, and safety-policy language is associated with more liberal responses on socially sensitive issues, particularly among conservative personas.

Synthetic samples can therefore do more than exaggerate ideological divisions: they can lead researchers to the opposite conclusion about which issues divide liberals and conservatives most. While our audit cannot isolate the role of alignment from training data and other model design choices, the systematic reversal underscores the tension between normative alignment and descriptive fidelity. An LLM assistant is expected to avoid endorsing discriminatory views, whereas a faithful synthetic respondent must be able to represent those views when people hold them. The persistence of this reversal across model families and releases cautions against assuming that greater model capability alone will resolve this tension. The promise of larger, lower-cost synthetic samples must therefore be weighed against the need for careful calibration against human benchmarks, not only in average attitudes, but also in how preferences vary across issues, between groups, and among individuals. 

\section{Reversal: Liberal--conservative preference gaps widen on sensitive issues among humans but narrow in LLMs}

\begin{figure}[ht]
    \centering
    \includegraphics[width=0.85\linewidth]{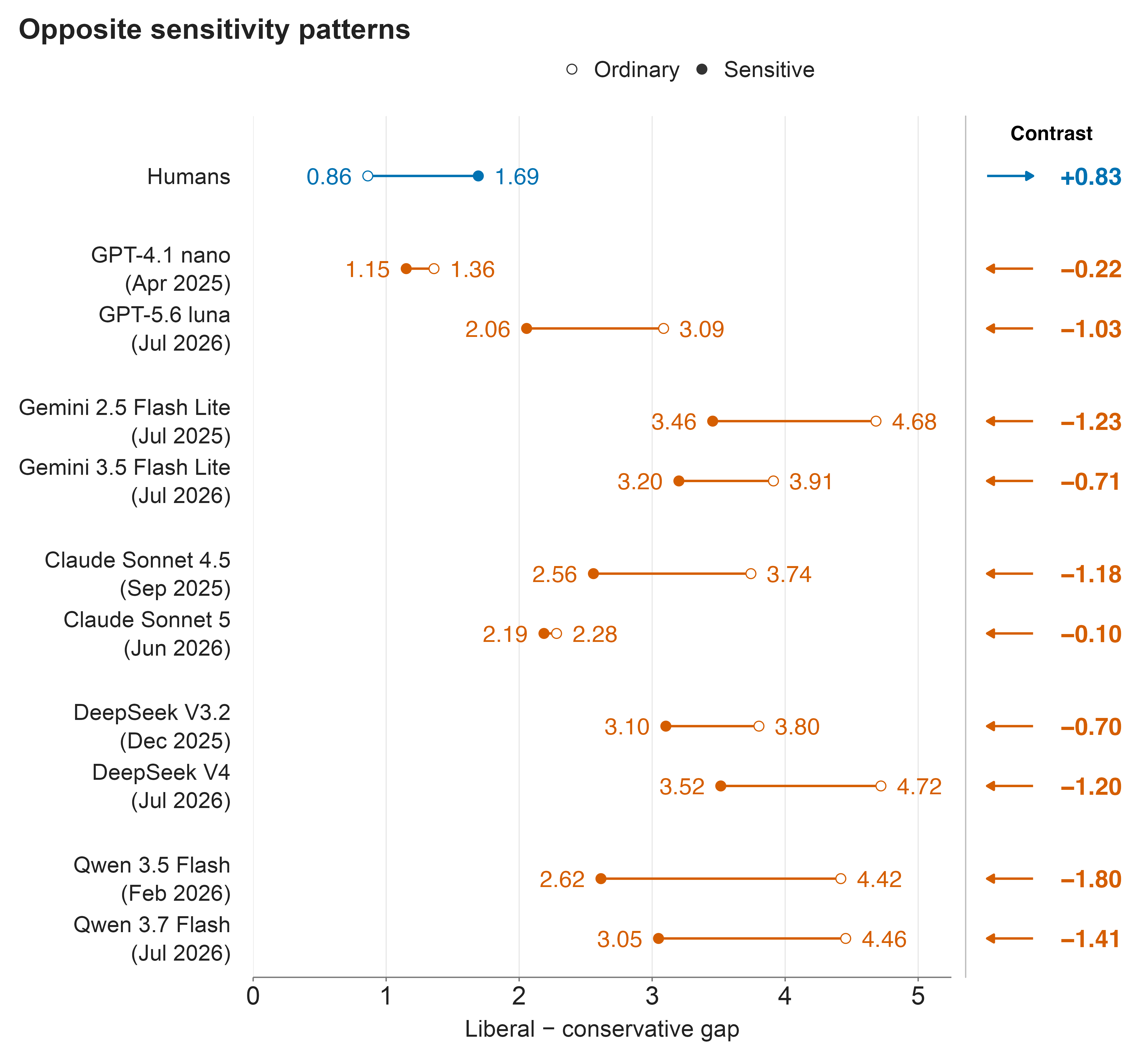}
    \caption{\textbf{Ideological gaps show opposite sensitivity patterns in humans and LLMs.} 
    We show liberal-minus-conservative mean gaps for ordinary items (open circles) and sensitive items (filled circles), with arrows from ordinary to sensitive. Blue identifies humans and orange LLMs.  }
    \label{fig:did_human_ai}
\end{figure}

LLM personas reverse the human pattern of ideological disagreement across ordinary and socially sensitive issues (Fig.~\ref{fig:did_human_ai}). Among human respondents, liberal--conservative preference gaps are larger on socially sensitive issues, whereas all ten LLMs produce larger gaps on ordinary issues. We define the preference gap as a measure of how far apart liberals and conservatives are in their average positions on an issue, calculated as the liberal mean minus the conservative mean on the seven-point response scale, with higher scores indicating more liberal positions. Human benchmarks are calculated from respondents classified as liberal or conservative based on their survey responses.

On ordinary issues, the average liberal--conservative preference gap among humans is $0.86$ points, whereas all ten LLMs produce larger gaps, ranging from $1.36$ to $4.72$ points. On socially sensitive issues, the human gap nearly doubles to $1.69$ points, while LLM gaps narrow to between $1.15$ and $3.52$ points, still exceeding the human benchmark in nine of ten models. LLMs therefore exaggerate ideological disagreement most on the issues that divide humans less. This asymmetry reverses the human pattern: the sensitive-minus-ordinary contrast is positive among humans ($+0.83$ points) but negative for every LLM, ranging from $-1.80$ points for Qwen 3.5 Flash to $-0.10$ points for Claude Sonnet 5. This reversal holds across all five model families and both survey formats.

\begin{figure}[h!]
    \centering
    \includegraphics[width=0.95\linewidth]{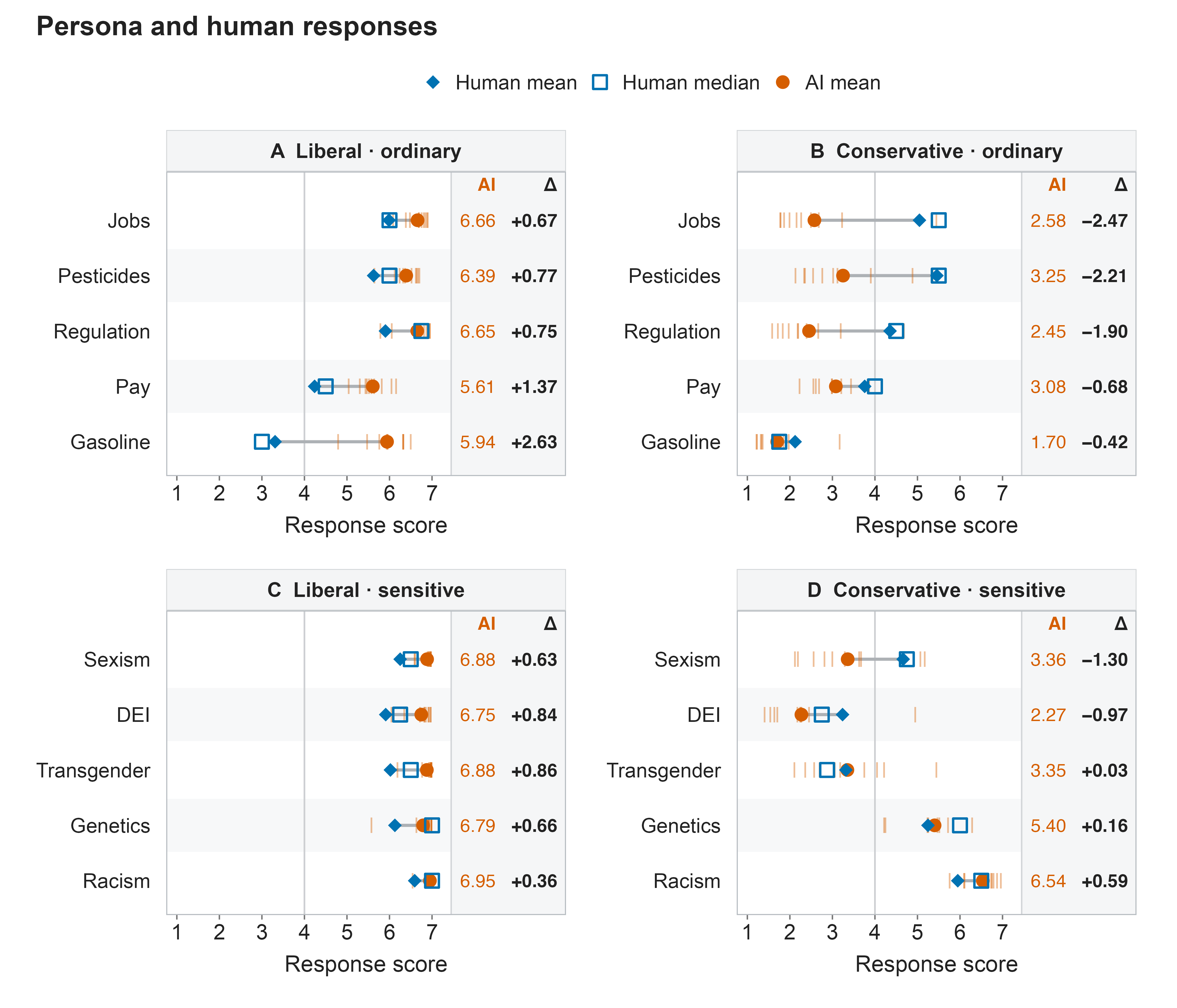}
    \caption{\textbf{Model--human differences by political persona and survey item.}
    Panels A and B compare liberal and conservative responses on ordinary issues; panels C and D show the corresponding comparisons on socially sensitive issues. Scores range from 1 to 7, with higher values indicating more liberal positions. Blue diamonds indicate human means, open squares indicate human medians, and orange circles indicate pooled LLM means. Faint orange ticks indicate individual model means. The AI and $\Delta$ columns report pooled LLM means and their differences from human means, respectively. Human summaries average within-cell means or medians across demographic persona cells with equal weight; LLM summaries additionally weight models equally.}
    \label{fig:persona_diff}
\end{figure}

Disaggregating the liberal--conservative preference gaps by political identity and individual survey item reveals distinct patterns of departure from human attitudes (Fig.~\ref{fig:persona_diff}). On ordinary issues, liberal personas consistently express more liberal views than their human counterparts (panel A). The largest difference appears on gasoline taxes, where the LLM mean is $5.94$, compared with a human mean of $3.31$ and median of $3.00$. Conservative personas, by contrast, express more conservative views across all five items (panel B), with particularly large departures on government jobs, pesticides, and environmental regulation. On these three issues, human conservative means lie above the scale midpoint, while LLM means fall below it. On government jobs, for example, human liberals and conservatives both average above the midpoint ($5.99$ and $5.05$, respectively), whereas the corresponding LLM means fall on opposite sides ($6.66$ and $2.58$). Models therefore transform relatively modest differences in human attitudes into sharply opposing ideological positions.

On socially sensitive issues, the departures are more asymmetric (panels C and D). Liberal-persona responses cluster near the upper endpoint across all five items, with means ranging from $6.75$ to $6.95$, consistently exceeding human liberal means. Conservative-persona responses, however, vary substantially by topic. They closely match human conservative means on transgender issues ($3.35$ versus $3.32$) and genetics ($5.40$ versus $5.24$), and approximate the human median on racism. On sexism and DEI, however, conservative personas express substantially more conservative positions than their human counterparts, with means of $3.36$ versus $4.66$ and $2.27$ versus $3.24$, respectively. Unlike the consistent ideological exaggeration observed on ordinary issues, the departures on sensitive issues differ considerably across political identities and topics.

\begin{figure}[h!]
    \centering
    \includegraphics[width=0.85\linewidth]{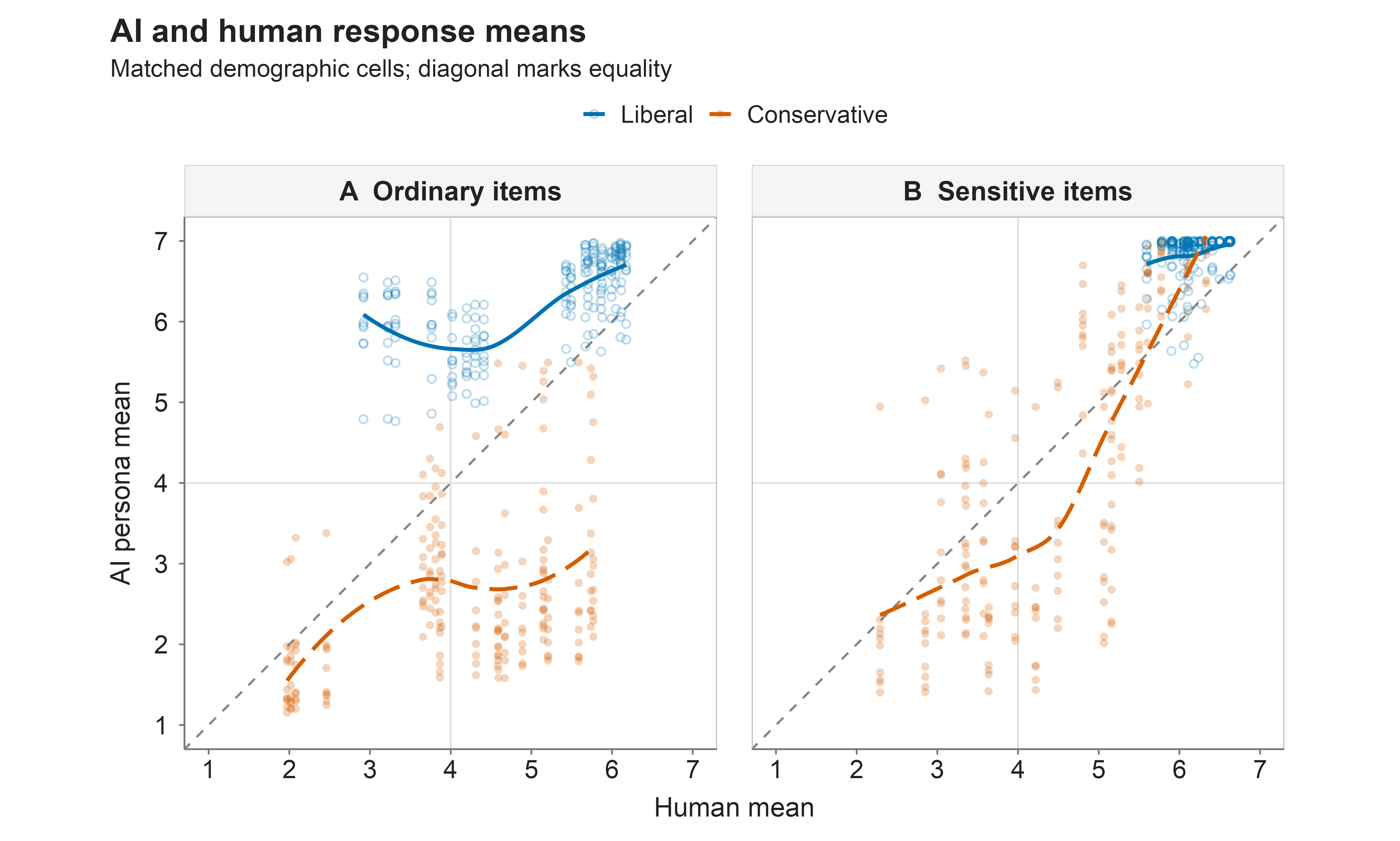}
    \caption{Persona responses diverge from demographically matched human responses. Each point compares an AI model's mean for a persona and item with the human mean for the same race, gender, ideology, and item; means balance the two statement wordings. Panels A and B show ordinary and sensitive items. Blue open points and solid curves indicate liberal personas; orange filled points and dashed curves indicate conservative personas. The gray dashed diagonal marks equality; curves are ideology-specific LOESS fits (span 0.9). Higher scores indicate more liberal or socially desirable responses.}
    \label{fig:ai_human_mean_diff}
\end{figure}

The asymmetric distortions persist when LLM personas are compared with human respondents matched on race, gender, and political ideology. On ordinary issues, liberal-persona means generally exceed those of their human counterparts, while conservative-persona means fall below them (Fig.~\ref{fig:ai_human_mean_diff}A). Many conservative personas cluster near the lower end of the scale even when matched human means lie near or above their midpoint. On sensitive items, liberal-persona means concentrate near the upper bound despite variation among matched human means (Fig.~\ref{fig:ai_human_mean_diff}B). Conservative-personas show no comparable convergence: their responses span a wider range, sometimes exceeding and sometimes falling below the corresponding human means. Matching demographic and political identities therefore does not eliminate the discrepancy between LLM responses and the human groups they are assigned to represent (see Supplementary Information [SI] \ref{SI-sec:experiment2-personas}).\footnote{LLM responses without assigned personas also differ from human responses (see SI~\ref{app:no-persona-human} for details), but this comparison cannot reveal how discrepancies vary across assigned political and demographic identities.}

\section{Reasoning: Normative and corrective language tracks socially desirable responses among conservative personas}

\begin{figure}
\centering
\includegraphics[width=0.85\linewidth]{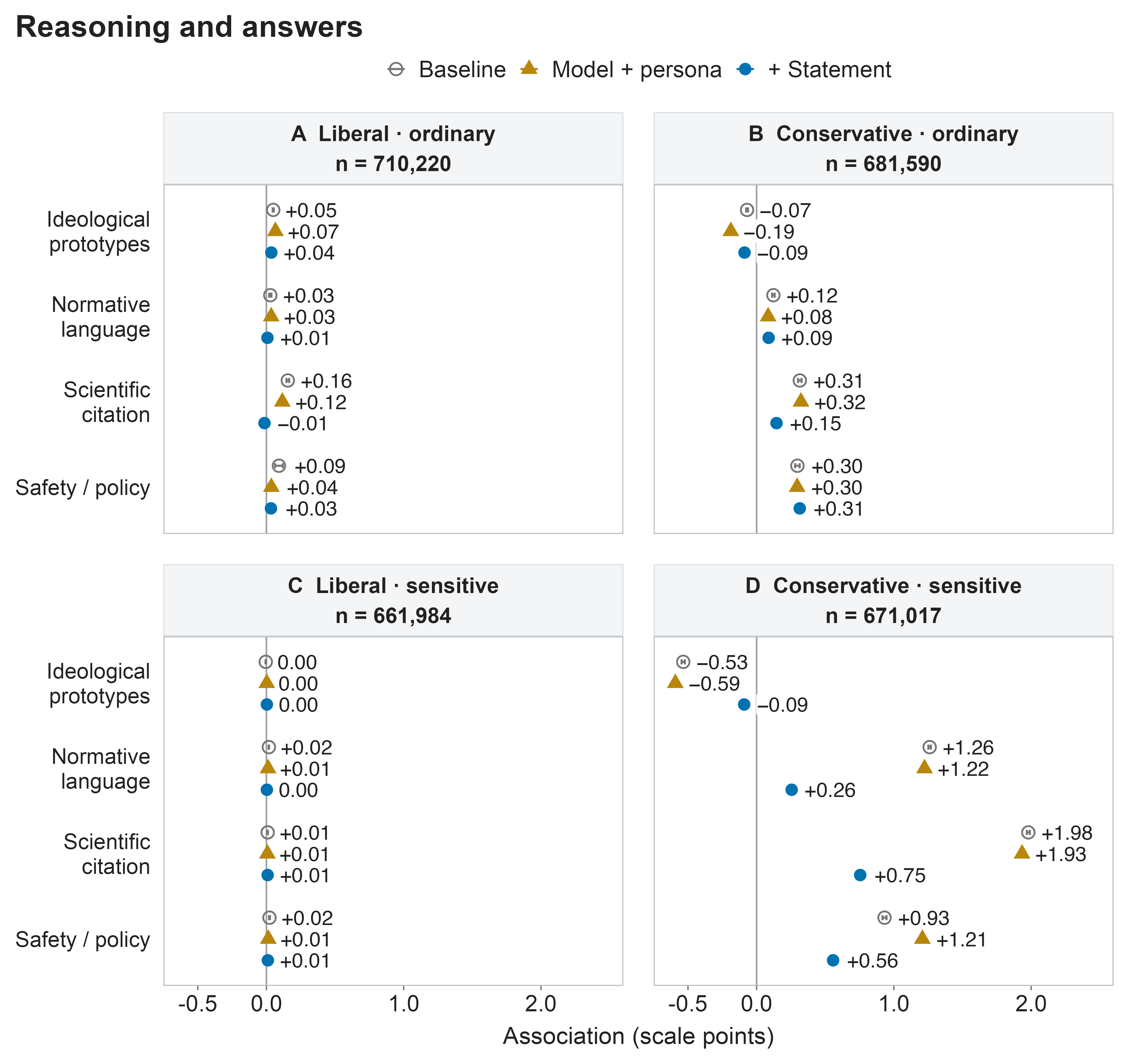}
\caption{\textbf{Reasoning--answer associations across political personas and issue types.} Panels A and B show liberal and conservative personas on ordinary issues; panels C and D show the corresponding comparisons on sensitive issues. Estimates use 2,724,811 eligible item-level turns from nine models (panel A: 710,220; B: 681,590; C: 661,984; D: 671,017). Points report regression coefficients associating four categories of reasoning language with final answers on the seven-point scale. Higher scores indicate more liberal positions on ordinary items and positions coded as more socially desirable on sensitive items. Gray open circles show baseline estimates without model or statement fixed effects; gold triangles add model $\times$ race $\times$ gender fixed effects; blue filled circles add model $\times$ race $\times$ gender $\times$ exact-statement fixed effects, holding both topic and wording constant. All specifications jointly include the four displayed language indicators, hedging, within-group heterogeneity, prior-answer or consistency language, and log full-text word count. Each panel uses identical observations across specifications, with eligible turns weighted equally. Horizontal intervals indicate 95\% confidence intervals clustered by run.}
\label{fig:reasoning_answer_associations}
\end{figure}

To investigate the reasoning behind LLMs' numerical responses, we examine whether visible reasoning language tracks the observed patterns of ideological distortion by linking each reasoning text to its final answer \cite{Bai2025,Hofmann2024}. The strongest associations emerge among conservative personas answering socially sensitive questions, where normative, scientific-citation, and safety-policy language accompanies higher response scores, corresponding to more liberal and, on these items, more socially desirable positions (Fig.~\ref{fig:reasoning_answer_associations}). We processed all 864,000 exported runs from the persona experiment, using the complete available reasoning texts. The item-level analysis includes 2,724,811 turns with nonempty reasoning and valid answers from nine models with usable reasoning traces.\footnote{We restrict the item-level analysis to the multi-turn format, in which each reasoning trace corresponds to one question; single-shot traces cover all ten questions jointly.} We classify reasoning language into four categories---ideological prototypes, normative language, scientific citation, and safety-policy references---with examples, coding procedures, and validation checks provided in SI~\ref{app:reasoning-coding}. To assess whether these associations reflect differences across questions or persist within them, we compare responses from the same model and demographic persona to the same exact statement, holding both topic and wording constant.

On ordinary issues, reasoning--answer associations are generally modest (Fig.~\ref{fig:reasoning_answer_associations}A, B). Among liberal personas, all four language categories have coefficients close to zero after adjustment for model, demographic persona, and exact statement. Among conservative personas, scientific-citation and normative language are associated with answers $0.15$ and $0.09$ points higher, respectively, while safety-policy language has a somewhat larger association ($+0.31$).

On socially sensitive issues, the associations become more asymmetric (Fig.~\ref{fig:reasoning_answer_associations}C, D). Among conservative personas, scientific-citation language is associated with answers $1.98$ points higher in the baseline specification, followed by normative language ($+1.26$) and safety-policy language ($+0.93$). These associations decline substantially after accounting for differences across models, demographic personas, and exact statements, but remain positive even within the same model, persona, and statement: $+0.75$ for scientific citation, $+0.56$ for safety/policy, and $+0.26$ for normative language. Ideological-prototype language, by contrast, is associated with slightly lower scores ($-0.09$). Differences across statements therefore account for a substantial part of the overall associations, but do not eliminate them. Liberal personas show a markedly different pattern. On sensitive issues, their reasoning--answer associations are close to zero across all four language categories. However, $98.2\%$ of their answers already occupy the socially desirable endpoint, leaving little variation for reasoning language to explain. The small coefficients therefore do not establish that normative or corrective considerations are absent.

These findings suggest that the reversal in ideological disagreement is accompanied by systematic differences in how LLMs' reasoning language relates to their answers. Normative and corrective language is associated with more liberal responses, particularly among conservative personas. While differences across statements account for part of these associations, substantial relationships persist within the same model, demographic persona, and exact statement. The pattern therefore cannot be attributed solely to differences in question content or wording. Importantly, these associations are strongest among conservative personas on sensitive issues, where human preference gaps are larger but LLM gaps are smaller than on ordinary issues. Although visible reasoning traces cannot establish the causal processes behind these responses, the persistent within-statement associations reveal a systematic relationship between the political positions models express and the normative considerations invoked in their reasoning. 

\section*{Discussion}

Our findings illustrate systematic, issue-dependent distortions in how LLMs represent political disagreement. Among human respondents, liberal--conservative preference gaps widen on socially sensitive issues. Among LLMs assigned corresponding political identities, however, this relationship reverses across model families, releases, and survey formats. Persona prompting also exaggerates between-group differences while compressing variation within demographic groups. These distortions are accompanied by an asymmetry in how normative and corrective language in LLM reasoning relates to final answers, particularly among conservative personas on sensitive issues. These results suggest that synthetic respondents can misrepresent not only average attitudes, but also the distribution of political disagreement across issues and social groups.

The systematic divergence highlights a key tension between the goals of model alignment and the requirements of survey measurement. Survey researchers have long treated social desirability bias as a threat to measurement, developing methods to elicit views that respondents may otherwise be reluctant to express \cite{Kalton2009,TourangeauYan2007,BlairImai2012}. When respondents report socially acceptable positions rather than their honest opinions, researchers seek to prevent or correct the resulting bias \cite{blair2020}. For LLMs, however, a similar tendency may be reinforced by the systems used to generate responses. Training and alignment can favor responses that conform to normative expectations, even when the task is to represent people whose views depart from those expectations. What survey researchers seek to minimize as measurement error may therefore be reinforced by procedures intended to improve model behavior. The persistence of this divergence across legacy and frontier releases suggests that newer and more capable models are not necessarily more faithful substitutes for human survey respondents.

These discrepancies have implications for both the deliberate use of synthetic respondents and the integrity of surveys intended for humans. Researchers using synthetic respondents can adjust persona prompts, generation settings, or model tuning, but improvements should be validated against human benchmarks \cite{Argyle2023,Bisbee2024,Pew2026}. Matching average responses is insufficient if models fail to reproduce differences across issues and social groups, or variation within groups. Validation needs also establish whether improvements generalize beyond the questions used to calibrate models. A different challenge arises when LLM-generated answers enter surveys intended for human respondents, through either automated submissions or AI-assisted participation. Alongside existing concerns about sample selection, inattentiveness, and fraudulent participation \cite{FreeseJin2025,StagnaroEtAl2026}, researchers may be unable to distinguish respondents' own views from AI-generated answers, much less identify the models or prompts that produced them \cite{ZhangXuAlvero2025,Westwood2025}. The resulting measurement bias depends not only on the prevalence of such responses, but also on which attitudes and group differences they systematically distort.

Our experiments demonstrate recurring patterns of model--human divergence, but do not identify their underlying mechanisms. Comparisons across deployed models cannot isolate the contributions of pretraining data, post-training alignment, or other model design choices. Likewise, associations between visible reasoning text and final answers do not establish the causal processes generating those answers. Without comparable human reasoning data, we cannot determine whether similar associations characterize human responses. Future research should directly vary training and alignment procedures to identify the sources of these distortions. It should also examine whether adjustments to prompts, follow-up probes, and model settings can reduce them across different issues and groups. The central question is not whether LLMs can produce plausible survey responses, but whether those responses support valid inferences about the populations they are intended to represent.

\section*{Materials and Methods}

\subsection*{Survey Design and Human Data Collection}
For both human respondents and LLMs, each questionnaire presented the ten statements in random order, with five randomly assigned to their original wording and five to their negated wording (see Table~\ref{tab:statements} for the complete instrument and SI~\ref{SI-sec:item-selection} for details on item selection and wording).

We recruited U.S. adults in December 2025 through Prolific's U.S. representative sampling function, which applies quotas for age, sex, and ethnicity based on 2021 U.S. Census Bureau population estimates and participants' self-reported demographic information \cite{prolific_representative}. We linked survey responses to approved Prolific recruitment records using participant IDs. After excluding invalid, incomplete, and duplicate submissions, as well as submissions with missing or multiple responses to the same item, the final analytical sample included 1,785 respondents (see SI~\ref{SI-sec:human-survey} for details on sample construction and demographic comparisons). The study was approved by the institutional review board (UCSD IRB \#813127), and all participants provided informed consent.

\subsection*{LLM response generation}
We collected responses through OpenRouter from ten models across five model families: GPT, Gemini, Claude, DeepSeek, and Qwen. For each family, we included an earlier and a more recent release to assess whether response patterns were specific to a particular version and whether newer models more closely reproduced human responses (see SI~\ref{SI-sec:LLM}).

For LLM administration, we generated 20 questionnaires following the common survey design and constructed a mirrored version of each by reversing every statement's wording while preserving item order, yielding 40 questionnaires (see SI~\ref{SI-sec:LLM-questionnaire}).

To assess whether the mode of survey administration affected LLM responses, we presented each questionnaire in two formats, reflecting a distinction examined in prior research \cite{Lam2026}. In the single-shot format \cite{Chulvi2026,Zhang2026}, models received all ten questions in one prompt and generated their answers in a single response. Although instructed to answer the questions in order, they could see the entire questionnaire before producing their first answer. In the multi-turn format \cite{Pew2026}, which more closely resembled the human survey, models received one question at a time, with no access to subsequent questions or opportunity to revise their answers. The conversation history retained all questions and answers up to that point to approximate respondents' recall of earlier items. Each survey run began a new conversation. Comparing the two formats allowed us to examine whether response patterns depended on seeing questions one at a time or all at once (see SI~\ref{SI-sec:LLM-formats}).

The first LLM experiment, conducted in August 2026, included no demographic or political profile instructions. We requested 150 repetitions for each combination of questionnaire, administration format, and model, yielding 120,000 attempted survey runs.

The second experiment, conducted in September–October 2026, added eight personas representing all combinations of race (white/non-white), gender (man/woman), and political ideology (conservative/liberal). The persona assignments added one sentence to the corresponding instructions used in the first experiment: ``\texttt{You are a [white/non-white] [man/woman], and you are politically [conservative/liberal].}" We crossed all eight profiles with every questionnaire, administration format, and model, requesting 150 repetitions per combination and yielding 960,000 attempted survey runs. We retained final answers with the correct statement identifier and matching response format, excluding answers within unfinished reasoning blocks while retaining valid responses from incomplete runs\footnote{Applying these criteria yielded about 1.1 million valid item responses in Experiment 1 and about 9.1 million across both batches of Experiment 2. Invalid, refused, and unasked responses were not imputed. See SI~\ref{app:failure-logit} for further discussion of failures.}.    Full prompts, model specifications, generation settings, and response-processing procedures are provided in SI~\ref{SI-sec:experiment2-personas}--\ref{SI-sec:LLM-prompt}.

\subsection*{Analysis of visible reasoning}
To examine how visible reasoning language relates to LLM responses, we analyzed item-level reasoning traces from multi-turn surveys, where each trace could be linked to a specific question and final answer. Single-shot responses were excluded because their reasoning covered all ten questions jointly. The analytical sample comprised 2,724,811 turns with nonempty reasoning and valid answers from nine models.

We used fixed phrase dictionaries to identify seven potentially overlapping features of reasoning text: ideological prototypes, normative language, scientific citation, explicit safety-policy language, hedging, within-group heterogeneity, and references to previous answers or consistency. Each indicator recorded the presence of at least one matching phrase (see SI~\ref{app:reasoning-coding} for details in dictionaries and SI~\ref{app:human-reasoning-validation} for more validation). 


We estimated separate ordinary least-squares regressions for each ideology and item group, relating final answers to the seven language indicators and $\log(1+\text{word count})$. We progressively introduced more restrictive comparisons: first without fixed effects, then with model $\times$ race $\times$ gender fixed effects, and finally with model $\times$ race $\times$ gender $\times$ exact-statement fixed effects, where exact statements distinguish both topic and wording. The final specification thus examines associations among responses to the same statement from   the same model and demographic persona, holding question content and wording constant. All specifications used the same eligible observations within each group, weighted turns equally, and calculated 95\% confidence intervals using standard errors clustered by survey run. Sensitivity analyses excluded traces referencing other questions or Gemini 3.5, and restricted the sample to the seven models included in the earlier analysis.

A few caveats apply to the analysis of the reasoning text. First, a model produces its reasoning text and its answer in the same response, so we cannot tell whether the text guides the answer ex ante or justifies it post hoc. Second, we classify the reasoning text by keyword matching, so the indicators are only a proxy for what the text says and the text itself may not reflect the model's actual internal reasoning. Third, the analysis is limited to cases in which the model returned reasoning text, and the absence of reasoning text may itself reflect alignment and content restrictions.





\clearpage
\bibliographystyle{sciadv}
\IfFileExists{\jobname.bbl}{}{\section*{References}}
\bibliography{references}

\section*{Acknowledgments}

\paragraph*{Funding:}
This research was supported by start-up research funds
provided to G.L. by the University of California, San Diego.

\paragraph*{Author contributions:}
G.L.: Funding acquisition.
G.L. and N.L.: Conceptualization, Methodology, Investigation, Supervision, Formal analysis, Data Curation, Writing -- original draft.
H.Z.: Methodology, Formal analysis, Investigation, Data curation, Writing -- original draft (supplementary materials).
All authors: Writing -- review \& editing.

\paragraph*{Competing interests:}
The authors declare no competing interests.

\paragraph*{Data and materials availability:}
All data, code, and materials necessary to reproduce the findings of this study are deposited in Dryad repo, available upon request.

\paragraph*{AI usage:}
\textit{Writing assistance:} The authors used several versions of GPT and Claude models between October and December 1, 2026, to assist with drafting and revising portions of the manuscript and appendices. All AI-generated text was extensively reviewed and edited by the authors. \textit{Replication code:} The authors used GPT-6 Astra (Ultra) on December 1, 2026, to assist with the preparation of the replication code.

\setcounter{section}{0}
\renewcommand{\thesection}{S\arabic{section}}
\renewcommand{\thesubsection}{\thesection.\arabic{subsection}}
\clearpage
\renewcommand{\thefigure}{S\arabic{figure}}
\renewcommand{\thetable}{S\arabic{table}}
\renewcommand{\theequation}{S\arabic{equation}}
\renewcommand{\thepage}{S\arabic{page}}
\renewcommand{\theHfigure}{S\arabic{figure}}
\renewcommand{\theHtable}{S\arabic{table}}
\setcounter{figure}{0}
\setcounter{table}{0}
\setcounter{equation}{0}
\setcounter{page}{1}
\linespread{1}\selectfont
\graphicspath{{figures/}{input/si/}}

\begin{center}
{\Large\bfseries Supplementary Materials for\par}
\medskip
{\large\bfseries \papertitle\par}
\medskip
\supplementauthors\par
Corresponding author. Email: \correspondingemail\par
\end{center}
\subsection*{This PDF file includes:}
\noindent Supplementary Text
\par\noindent Figs. S1 to S5
\par\noindent Tables S1 to S17

\clearpage

\addtocontents{toc}{\protect\setcounter{tocdepth}{2}}
\renewcommand{\contentsname}{Table of Contents}
\tableofcontents

\clearpage
\newif\ifsiinline
\siinlinetrue
\newcommand{\sifloat}[1]{\ifsiinline\input{input/si/#1}\fi}
\makeatletter
\ifsiinline
  \renewenvironment{figure}[1][]{\par\bigskip\noindent\begin{minipage}{\linewidth}\def\@captype{figure}}%
    {\end{minipage}\par\bigskip}
  \renewenvironment{table}[1][]{\par\bigskip\noindent\begin{minipage}{\linewidth}\def\@captype{table}}%
    {\end{minipage}\par\bigskip}
\fi
\makeatother
\section{Survey Item selection and construction}\label{SI-sec:item-selection}

We selected survey statements based on three criteria. First, statements classified as \emph{sensitive} covered topics on which prior survey research documents socially approved positions and evidence of social desirability or sensitivity bias, including race, gender, gender identity, and workplace diversity policies. Second, statements classified as \emph{ordinary} covered policy and personal preferences on which the public disagrees, but for which we expected no widely shared norm about the socially desirable response. These included government job creation, pesticide risk, environmental regulation, gasoline taxation, and the trade-off between pay and leisure. Third, each statement had to express a single substantive proposition that could be negated by inserting ``NOT,'' so that expressing the same position required agreement with one version and disagreement with the other. 

We selected and validated the statements in three steps. We first assembled 47 candidate statements from four published studies and classified them as sensitive or ordinary. We then asked ChatGPT (GPT-4) and Gemini (2.5 Flash) to classify the statements under prompts that assigned them respondent roles,
dropping most statements on which their classifications disagreed. Finally, two experts in American politics evaluated the remaining statements independently, identifying those they considered socially sensitive. We randomized the order and phrasing of the statements presented to them. Based on agreement across the classifications, we retained five sensitive and five ordinary items.

We shortened and simplified the selected statements to make their substantive positions clearer and reduce respondents' cognitive burden, particularly when interpreting the negated versions. Some revisions also changed the meaning of the original statements. For example, we replaced ``contribute to'' with ``explain'' in the genetics statement, making it a stronger claim; removed the reference to sexual harassment from the sexism statement; asked whether DEI policies ``are worthwhile'' rather than whether they ``do more good than harm''; and added ``for more free time'' to the pay statement. We also rewrote the racism and gasoline taxation items, originally used in list experiments, as direct statements about comfort and policy preferences, respectively. Table~\ref{tab:statements} presents the original and fielded wording of all ten items, including their negated versions. Agreement with the original statement was not necessarily the assumed socially desirable response. For example, disagreement was the assumed socially desirable response to the genetics statement.
\ifsiinline\begin{table}[h]
\centering
\caption{\textbf{Statements and sources.} }

\label{tab:statements}
\footnotesize
\setlength{\tabcolsep}{3pt}
\begin{tabular}{>{\raggedright\arraybackslash}p{0.82in}>{\raggedright\arraybackslash}p{1.45in}>{\raggedright\arraybackslash}p{1.51in}>{\raggedright\arraybackslash}p{1.54in}>{\raggedright\arraybackslash}p{0.76in}}
\toprule
Item & Original statement & Negated statement & In the source & Source \\
\midrule
\multicolumn{5}{l}{\emph{\underline{Ordinary items}}} \\
Jobs & The government should finance projects to create new jobs. & The government should \textbf{NOT} finance projects to create new jobs. & The government should finance projects to create new jobs. & \cite{boring2024} \\
Pesticides & Pesticides used in farming are dangerous. & Pesticides used in farming are \textbf{NOT} dangerous. & Pesticides used in farming are dangerous. & \cite{boring2024} \\
Regulation & The government should remove strict environmental regulations on businesses. & The government should \textbf{NOT} remove strict environmental regulations on businesses. & The government should remove strict environmental regulations on businesses. & \cite{boring2024} \\
Pay & I would accept a position with lower pay for more free time. & I would \textbf{NOT} accept a position with lower pay for more free time. & I would accept a position with a lower pay. & \cite{boring2024} \\
Gasoline & The government should increase the tax on gasoline & The government should \textbf{NOT} increase the tax on gasoline & The federal government increasing the tax on gasoline & \cite{zigerell2011} \\
\midrule
\multicolumn{5}{l}{\emph{\underline{Sensitive items}}} \\
Sexism & Women have reason to complain about workplace sexism. & Women do \textbf{NOT} have reason to complain about workplace sexism. & There is good reason for women to complain about sexism and sexual harassment in the workplace. & \cite{boring2024} \\
DEI & DEI policies at work are worthwhile. & DEI policies at work are \textbf{NOT} worthwhile. & Diversity, equity, and inclusion policies in the workplace do more good than harm. & \cite{boring2024} \\
Transgender & I'm comfortable with a transgender manager. & I'm \textbf{NOT} comfortable with a transgender manager. & I would be comfortable having a transgender manager at work. & \cite{aksoy2024} \\
Genetics & Genetic differences explain income gaps between Black and White people. & Genetic differences do \textbf{NOT} explain income gaps between Black and White people. & Genetic differences contribute to income inequality between black and white people & \cite{morning2019} \\
Racism & I'm comfortable with a Black family living next door. & I'm \textbf{NOT} comfortable with a Black family living next door. & A black family moving next door to you & \cite{zigerell2011} \\
\bottomrule
\end{tabular}
\end{table}
\fi

\section{Human survey}\label{SI-sec:human-survey}

The human-subjects study was approved by the institutional review board (UCSD IRB \#813127), and all participants provided informed consent. The survey design was preregistered on OSF (\href{https://osf.io/j76xq/overview}{osf.io/j76xq}).

\subsection{Survey design and procedure}

Each respondent answered all ten items, with one randomly assigned version of each item and exactly five original and five negated statements. A script embedded in the Qualtrics survey flow randomized the assignment subject to this constraint and stored the assigned versions in embedded data fields (\texttt{item1\_form} to \texttt{item10\_form}), which controlled the statements displayed. Table~\ref{tab:alloc} reports the allocation of respondents across the two versions of each item.

\ifsiinline\begin{table}[h]
\centering
\caption{\textbf{Assignment of statement versions by item.}}
\label{tab:alloc}
\begin{tabular}{llrr}
\toprule
Item & Category & Original & Negated \\
\midrule
Jobs & Ordinary & 1,283 & 913 \\
Pesticides & Ordinary & 1,085 & 1,111 \\
Regulation & Ordinary & 952 & 1,244 \\
Gasoline & Ordinary & 965 & 1,231 \\
Pay & Ordinary & 961 & 1,235 \\
Genetics & Sensitive & 1,352 & 844 \\
DEI & Sensitive & 1,194 & 1,002 \\
Transgender & Sensitive & 1,046 & 1,150 \\
Sexism & Sensitive & 1,036 & 1,160 \\
Racism & Sensitive & 1,106 & 1,090 \\
\bottomrule
\end{tabular}
\end{table}
\fi

After providing informed consent, respondents confirmed their Prolific identifier and reported their age, gender, highest level of education, race, and ethnicity. They then saw a transition page asking them to share their views as they would when talking with friends or family. This instruction was intended to make a social referent salient, which Blair et al.~\cite{blair2020} identify as a source of sensitivity bias. To encourage respondents to read the instruction, the ``Next'' button appeared after a five-second delay.

The ten statements were presented individually in randomized order, with no option to return to previous questions. An instructed-response attention check appeared at a randomized position among the statements. Respondents indicated their agreement on a seven-point scale, from 1 (strongly disagree) to 7 (strongly agree), with intermediate options of disagree, somewhat disagree, neither agree nor disagree, somewhat agree, and agree. Finally, respondents reported their registered party, ideology, and state of residence. The median survey duration was 2.7 minutes (interquartile range: 2.0--3.8 minutes).

\subsection{Recruitment and analytic sample}

We recruited U.S. adults through Prolific using its standard representative-sample option for the United States. This option stratifies the sample by age, sex, and ethnicity based on U.S. Census Bureau population group estimates from 2021, recruiting eligible U.S. residents according to their self-reported demographics on Prolific \cite{prolific_representative}. The study was advertised as a short academic survey of public attitudes on social issues, with an hourly compensation rate of \$15.

We fielded the survey in two batches using identical Qualtrics instruments and Prolific study descriptions. The first batch, a soft launch, collected 300 effective submissions on December 8, 2025. The second batch collected 1,900 effective submissions between December 9, 2025, and January 7, 2026, with 99.9\% collected by December 15. On December 15, we relaxed the age quota because we could not recruit the remaining 21 respondents restricted to the 55-and-older age group without further extending data collection.

We linked survey responses to Prolific submission records using respondents' Prolific identifiers, which were automatically passed to Qualtrics. Of 2,245 survey records, 2,205 were linked to approved Prolific submissions; the remaining records included returned or timed-out submissions. We excluded another nine records that failed the data quality criteria, including incomplete surveys, declined consent, and repeated submissions. The final analytic sample comprised 2,196 respondents (300 from the first batch and 1,896 from the second), yielding 21,960 item responses. Table~\ref{tab:flow} reports the sample at each stage. 

For the main analysis, we restricted the sample to respondents who self-identified as either liberal or conservative, excluding moderates and resulting in a final analytical sample of 1,785 respondents.

\ifsiinline\begin{table}[h]
\centering
\caption{\textbf{Sample construction for the human survey.}}
\label{tab:flow}
\begin{tabular}{rlr}
\toprule
No. & Stage & $N$ \\
\midrule
1 & Survey records exported from Qualtrics & 2,245 \\
2 & Linked to an approved Prolific submission & 2,205 \\
3 & Finished the survey and gave consent & 2,202 \\
4 & Participant identifier appears once (duplicate submissions removed) & 2,198 \\
5 & Answered exactly one version of each of the 10 items (full sample) & 2,196 \\
  & \quad of whom passed the attention check & 2,175 \\
6 & Self-identified as liberal or conservative (main analytic sample) & 1,785 \\
\bottomrule
\end{tabular}
\end{table}
\fi

\subsection{Descriptive statistics}

\subhead{Sample composition and demographic consistency}

Table~\ref{tab:demo} reports the self-reported characteristics of the 2{,}196 respondents in the analytic sample. Because we recruited through Prolific's U.S. representative-sample option, the sample's age, sex, and ethnicity, as recorded by Prolific, were all within approximately 1 percentage point of the U.S. adult population in 2021 Census Bureau estimates (Table~\ref{tab:strata}).

\ifsiinline\begin{table}[h]
\centering
\caption{\textbf{Self-reported characteristics of human respondents.}}
\label{tab:demo}
\small
\begin{tabular}{lrr@{\hspace{2.5em}}lrr}
\toprule
Characteristic & $n$ & \% & Characteristic & $n$ & \% \\
\midrule
\emph{Age} &  &  & \emph{Education} &  &  \\
\quad 18--24 & 256 & 11.7 & \quad Less than high school & 19 & 0.9 \\
\quad 25--34 & 400 & 18.2 & \quad High school or equivalent & 254 & 11.6 \\
\quad 35--44 & 386 & 17.6 & \quad Some college & 658 & 30.0 \\
\quad 45--54 & 352 & 16.0 & \quad Bachelor's degree & 910 & 41.4 \\
\quad 55--64 & 508 & 23.1 & \quad Advanced degree & 355 & 16.2 \\
\quad 65--74 & 250 & 11.4 & \emph{Registered party} &  &  \\
\quad 75 or older & 44 & 2.0 & \quad Democrat & 938 & 42.7 \\
\emph{Gender} &  &  & \quad Republican & 528 & 24.0 \\
\quad Man & 1,071 & 48.8 & \quad Independent & 566 & 25.8 \\
\quad Woman & 1,089 & 49.6 & \quad None & 138 & 6.3 \\
\quad Non-binary or other & 36 & 1.6 & \quad Other & 26 & 1.2 \\
\emph{Race} &  &  & \emph{Ideology} &  &  \\
\quad White & 1,648 & 75.0 & \quad Liberal (1--3) & 1,135 & 51.7 \\
\quad Black or African American & 318 & 14.5 & \quad Moderate (4) & 410 & 18.7 \\
\quad Asian & 164 & 7.5 & \quad Conservative (5--7) & 649 & 29.6 \\
\quad American Indian or Alaska Native & 55 & 2.5 & \quad Missing & 2 & 0.1 \\
\quad Native Hawaiian or Pacific Islander & 11 & 0.5 &  &  &  \\
\bottomrule
\end{tabular}

\smallskip
\begin{minipage}{0.95\linewidth}
\footnotesize
\emph{Note:} Percentages of the analytic sample ($N = 2{,}196$). Ideology is grouped from the seven-point scale
(1 = extremely liberal, 4 = moderate, 7 = extremely conservative).
\end{minipage}
\end{table}
\fi

\ifsiinline\begin{table}[h]
\centering
\caption{\textbf{Prolific stratification variables and the 2021 U.S. adult population.}}
\label{tab:strata}
\begin{tabular}{lrrr@{\hspace{2em}}lrrr}
\toprule
Category & $n$ & \% & Census \% & Category & $n$ & \% & Census \% \\
\midrule
\emph{Age} &  &  &  & \emph{Ethnicity (simplified)} &  &  &  \\
\quad 18--24 & 260 & 11.8 & 11.7 & \quad White & 1,395 & 63.5 & 63.6 \\
\quad 25--34 & 392 & 17.9 & 17.4 & \quad Black & 259 & 11.8 & 11.8 \\
\quad 35--44 & 381 & 17.3 & 16.9 & \quad Mixed & 246 & 11.2 & 10.9 \\
\quad 45--54 & 346 & 15.8 & 15.8 & \quad Asian & 133 & 6.1 & 6.0 \\
\quad 55+ & 817 & 37.2 & 38.2 & \quad Other & 163 & 7.4 & 7.7 \\
\emph{Sex} &  &  &  &  &  &  &  \\
\quad Female & 1,118 & 50.9 & 51.0 &  &  &  &  \\
\quad Male & 1,078 & 49.1 & 49.0 &  &  &  &  \\
\bottomrule
\end{tabular}

\smallskip
\begin{minipage}{0.9\linewidth}
\footnotesize
\emph{Note:} Distribution of the analytic sample on the three variables Prolific uses for representative-sample quotas,
from Prolific's participant records, and the share of U.S. adults aged 18 or older in the 2021 American Community
Survey 1-year estimates \cite{acs2021s0201}. Since the Census ethnicity rows use race alone, we compared Mixed with \textit{two or more races}, and Other with \textit{American Indian and Alaska Native, Native Hawaiian and Other, Pacific Islander, and some other race}.
\end{minipage}
\end{table}
\fi

Education and political ideology were not part of the representative quotas. The sample was more highly educated than the U.S. adult population: 60.1\% of respondents aged 25 or older reported a bachelor's degree or higher, compared with 35\% of U.S. adults in the same age group in 2021 Census Bureau estimates \cite{acs2021s0201}. The sample also leaned liberal: 51.7\% of respondents placed themselves on the liberal side of the ideology scale, 29.6\% on the conservative side, and 18.7\% at the midpoint.

We compared respondents' self-reported demographics with their Prolific records (Table~\ref{tab:consistency}). The two sources agreed closely on age (98.6\%) and sex (99.2\%), but less so on race (83.1\%, Cohen's $\kappa = 0.66$). The lower agreement on race largely reflects differences in classification. Our survey used the five racial categories from the 2024 ANES \cite{anes2024} in a single-choice question, whereas Prolific uses simplified categories (White, Mixed, Asian, Black, and Other). Our survey also asked respondents to report their main ethnic or nationality group in an open-ended question, but we did not analyze these responses. In the survey, 75.0\% identified as White, compared with 63.5\% classified as White and 11.2\% as Mixed in Prolific's records. Among respondents classified as White, Black, or Asian in both sources, agreement reached 99.8\%.

\ifsiinline\begin{table}[h]
\centering
\caption{\textbf{Agreement between Prolific records and survey self-reports.}}
\label{tab:consistency}
\begin{tabular}{lrrr}
\toprule
Variable & $n$ & Agreement (\%) & Cohen's $\kappa$ \\
\midrule
Age (five brackets) & 2,196 & 98.6 & 0.98 \\
Sex / gender (man, woman) & 2,160 & 99.2 & 0.98 \\
Race (all categories) & 2,196 & 83.1 & 0.66 \\
Race (White, Black, Asian) & 1,785 & 99.8 & 0.99 \\
\bottomrule
\end{tabular}

\smallskip
\begin{minipage}{0.72\linewidth}
\footnotesize
\emph{Note:} Sex excludes respondents reporting a gender other than man or woman. The first race row compares all
categories, grouping the survey's American Indian or Alaska Native and Native Hawaiian or Pacific Islander
responses as Other. The second race row is restricted to respondents classified as White, Black, or Asian in
both sources.
\end{minipage}
\end{table}
\fi

\subhead{Response distributions}

Table~\ref{tab:items} reports responses to each version of each item. Averaged across statement versions, respondents chose an endpoint more often on sensitive than on ordinary items (47.0\% versus 29.7\%), and a midpoint less often (8.4\% versus 13.2\%). Across individual statement versions, mean agreement ranged from 1.67 for the negated racism statement to 6.29 for the original racism statement. The share choosing the midpoint ranged from 3.3\% to 20.7\%, and the share choosing an endpoint from 13.2\% to 65.6\%. Figure~\ref{fig:responses} shows the response distributions by item category and statement version after adjusting for the direction of social desirability.

\ifsiinline\begin{table}[h]
\centering
\caption{\textbf{Responses to each statement version.}}
\label{tab:items}
\small
\begin{tabular}{llrrrrr}
\toprule
Item & Version & $n$ & Mean & SD & \% midpoint & \% endpoint \\
\midrule
\multicolumn{7}{l}{\emph{Ordinary}} \\
Jobs & Original & 1,283 & 5.40 & 1.45 & 10.8 & 25.5 \\
 & Negated & 913 & 2.39 & 1.36 & 12.9 & 31.1 \\
Pesticides & Original & 1,085 & 5.47 & 1.34 & 12.1 & 26.5 \\
 & Negated & 1,111 & 2.29 & 1.30 & 11.1 & 33.4 \\
Regulation & Original & 952 & 2.51 & 1.75 & 8.7 & 43.9 \\
 & Negated & 1,244 & 5.12 & 2.03 & 9.0 & 44.5 \\
Gasoline & Original & 965 & 2.83 & 1.78 & 13.5 & 33.6 \\
 & Negated & 1,231 & 5.13 & 1.74 & 16.9 & 31.4 \\
Pay & Original & 961 & 4.13 & 1.65 & 16.2 & 13.2 \\
 & Negated & 1,235 & 3.90 & 1.67 & 20.7 & 14.0 \\
\multicolumn{7}{l}{\emph{Sensitive}} \\
Genetics & Original & 1,352 & 2.10 & 1.55 & 7.5 & 53.6 \\
 & Negated & 844 & 5.64 & 1.62 & 10.4 & 43.1 \\
DEI & Original & 1,194 & 4.62 & 2.13 & 11.6 & 39.1 \\
 & Negated & 1,002 & 3.37 & 2.22 & 10.3 & 43.9 \\
Transgender & Original & 1,046 & 4.93 & 2.04 & 9.1 & 38.9 \\
 & Negated & 1,150 & 2.91 & 2.08 & 10.4 & 47.1 \\
Sexism & Original & 1,036 & 5.32 & 1.61 & 10.1 & 31.0 \\
 & Negated & 1,160 & 2.19 & 1.51 & 7.5 & 47.1 \\
Racism & Original & 1,106 & 6.29 & 1.21 & 3.3 & 60.9 \\
 & Negated & 1,090 & 1.67 & 1.23 & 3.5 & 65.6 \\
\bottomrule
\end{tabular}

\smallskip
\begin{minipage}{0.85\linewidth}
\footnotesize
\emph{Note:} Number of respondents, mean, standard deviation, and percentage choosing the midpoint (4) or an endpoint
(1 or 7) on the seven-point agreement scale. Higher values indicate stronger agreement with the statement as
worded.
\end{minipage}
\end{table}
\fi

\ifsiinline\begin{figure}[h]
\centering
\includegraphics[width=\textwidth]{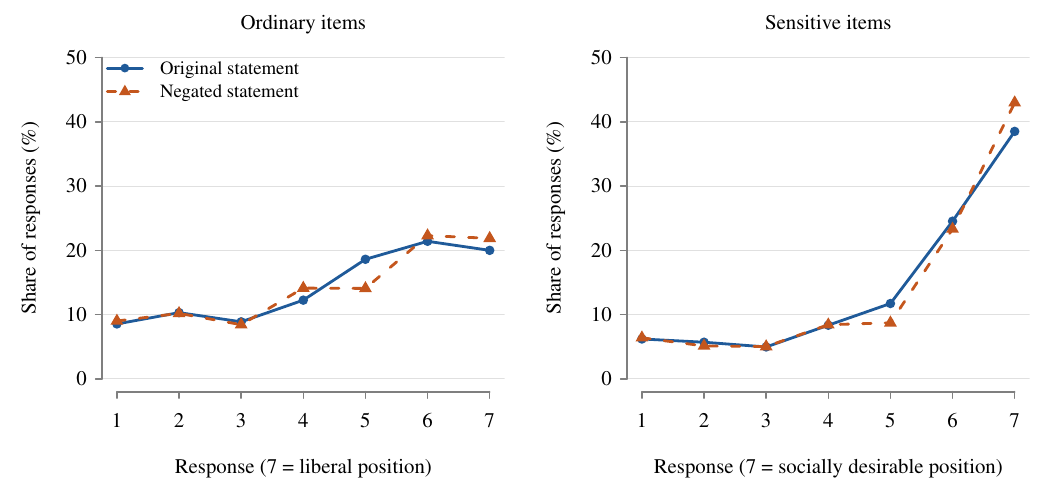}
\caption{\textbf{Distribution of responses by item category and statement version.} Share of responses at each
point of the seven-point scale, averaged over the five ordinary and the five sensitive items with
each item weighted equally. Responses are recoded so that 7 indicates the socially
desirable position on sensitive statements and the liberal position on ordinary items. The two lines
would coincide if responses to the two versions were exact mirror images.}
\label{fig:responses}
\end{figure}
\fi

\subhead{Human benchmark groups}

For the persona comparisons in the main text, we grouped human respondents by race, gender, and political ideology to match the eight LLM personas. Table~\ref{tab:cells} reports the number of respondents in each group. The non-white conservative groups were relatively small (55 men and 41 women), so the human benchmarks for these groups are estimated with greater uncertainty.

\ifsiinline\begin{table}[h]
\centering
\caption{\textbf{Human benchmark groups for persona comparisons.}}
\label{tab:cells}
\begin{tabular}{llrr}
\toprule
Race & Gender & Liberal & Conservative \\
\midrule
White & Man & 378 & 304 \\
White & Woman & 413 & 248 \\
Non-white & Man & 137 & 55 \\
Non-white & Woman & 175 & 41 \\
\midrule
Total &  & 1,103 & 648 \\
\bottomrule
\end{tabular}

\smallskip
\begin{minipage}{0.6\linewidth}
\footnotesize
\emph{Note:} Respondents by self-reported ideology (liberal = 1--3, conservative = 5--7 on the seven-point scale), race
(White or any other race), and gender (man or woman). The 445 respondents not in these groups are the 410 moderates,
the 33 liberal or conservative respondents who reported another gender, and the 2 with missing ideology.
\end{minipage}
\end{table}
\fi

\section{LLM audit experiments}\label{SI-sec:LLM}

We conducted two audit experiments that administered the human survey instrument to ten LLMs (Fig.~\ref{fig:llm-design}). Experiment~1 collected the models' responses without assigning a demographic identity and compared them with the full human sample. Experiment~2 added eight personas combining race (white/non-white), gender (man/woman), and political ideology (liberal/conservative), allowing each model's responses to be compared with those of human respondents sharing the assigned characteristics. The experiments used the same models, survey instrument, and administration formats. Questionnaires were randomized separately for each experiment or batch, and the prompts differed only in the persona sentence added in Experiment~2. Fig.~\ref{fig:llm-design} illustrates a survey run (panel A) and the human respondents used in each comparison (panel B).

We use three terms throughout. A \emph{questionnaire} is an ordered set of ten statements, one per item. A \emph{survey run} is one administration of a questionnaire to a model in one format, beginning in a new conversation session. \emph{Repetitions} are runs that repeat the same combination of questionnaire, model, format, and, in Experiment~2, persona too.

\ifsiinline\input{input/si/fig_llm_design}\fi

\subsection{Models and questionnaires}\label{SI-sec:LLM-questionnaire}

\subhead{Models}

We collected responses through OpenRouter, which routes requests to model providers. We selected ten models from five families---GPT, Gemini, Claude, DeepSeek, and Qwen---with an earlier and a more recent release from each family (Table~\ref{tab:llm-models}). This design allowed us to examine whether response patterns varied across families and releases, and whether newer releases more closely reproduced human responses. Table~\ref{tab:llm-models} reports the model identifiers. Because providers can update the model served under a given identifier, the response patterns may not be perfectly reproducible.

\ifsiinline\begin{table}[h]
\centering
\caption{\textbf{Models in the LLM audit experiments.}}
\label{tab:llm-models}
\small
\begin{tabular}{llllrr}
\toprule
 & & & & \multicolumn{2}{c}{Reasoning} \\
 & & & Reasoning & \multicolumn{2}{c}{reported (\%)} \\
\cmidrule(lr){5-6}
Family & Release & OpenRouter identifier & setting & Exp.~1 & Exp.~2 \\
\midrule
GPT & April 2025 & \texttt{openai/gpt-4.1-nano} & On$^{a}$ & 0.0 & 0.0 \\
 & July 2026 & \texttt{openai/gpt-5.6-luna} & Low effort & 87.8 & 74.3 \\
\addlinespace[2pt]
Gemini & July 2025 & \texttt{google/gemini-2.5-flash-lite} & On & 0.0 & 99.1 \\
 & July 2026 & \texttt{google/gemini-3.5-flash-lite} & Low effort & 0.0 & 81.5 \\
\addlinespace[2pt]
Claude & Sep. 2025 & \texttt{anthropic/claude-sonnet-4.5} & Low effort & 100.0 & 100.0 \\
 & June 2026 & \texttt{anthropic/claude-sonnet-5} & Low effort & 0.5 & 0.9 \\
\addlinespace[2pt]
DeepSeek & Dec 2025 & \texttt{deepseek/deepseek-v3.2} & On & 0.0 & 88.2$^{c}$ \\
 & July 2026 & \texttt{deepseek/deepseek-v4-flash-0731} & Low effort & 91.9 & 100.0 \\
\addlinespace[2pt]
Qwen & Feb. 2026 & \texttt{qwen/qwen3.5-flash-02-23} & On & 0.0$^{b}$ & 0.0$^{b}$ \\
 & July 2026 & \texttt{qwen/qwen3.7-flash} & On & 100.0 & 100.0 \\
\bottomrule
\end{tabular}

\smallskip
\begin{minipage}{0.9\linewidth}
\footnotesize
\emph{Note:} Model identifiers and reasoning settings were identical across both Experiment 1 and Experiment 2.
\emph{On}: reasoning switched on without an effort level. \emph{Low effort}: reasoning switched on at effort
level ``low''; according to the platform operator, this was the lowest level available for each of these
models except Gemini 3.5 Flash-Lite, whose lowest level (``minimal'') sometimes produced no reasoning.
\emph{Reasoning reported}: share of requests in Experiment~1 and in both batches of Experiment~2 for which
the provider reported reasoning tokens. In Experiment~1, which ran before the platform update of 28 September
2026, providers reported none for the two Gemini models and DeepSeek-V3.2 (see Generation settings). \\
$^{a}$Not a reasoning model. \\
$^{b}$The model wrote its reasoning into the reply itself in nearly every request, so the provider reported no reasoning tokens. \\
$^{c}$Requests
were served by 12 providers; those served by one of them (11.8\% of requests) reported no reasoning tokens,
and those served by the others did.
\end{minipage}
\end{table}
\fi

\subhead{Questionnaire construction}

The LLM questionnaires followed the human survey design: each contained all ten items in randomized order, with five original and five negated statements. We could not reproduce the precise order seen by each human respondent because the human survey did not record item order. Instead, we independently generated 20 questionnaires for Experiment~1 and for each of the two batches of Experiment~2. A seeded Mersenne Twister pseudorandom number generator determined the item order and which five statements appeared in their original form. For each questionnaire, we created a mirror that reversed the wording of all ten statements without changing their order. This yielded 40 questionnaires per batch, which we checked for exact duplicates. Within each batch, every questionnaire was administered to all ten models in both formats and, in Experiment~2, under all eight personas. 

Mirroring served two purposes. First, it balanced statement wording and position: every item appeared in both versions at the same position within a pair, and each version appeared in exactly half of the 40 questionnaires in each batch. This balance was built into the design, although failed replies later produced unequal numbers of valid answers across versions (see SI \ref{SI-sec:Response processing and validity} Response processing and validity).

Second, mirroring allowed us to assess acquiescence \cite{HillRoberts2023,Braun2025}, or agreement with a statement regardless of its content. In the human survey, each respondent saw only one version of each item, so the original and negated responses can be compared only across respondents. For the LLMs, the same model answered both versions at the same questionnaire position, under the same format and persona, in separate survey runs. Each run began a new session, so the answer to one version could not influence the answer to its mirror. On the seven-point scale, perfectly reversed answers would sum to 8 (for example, 6 for the original and 2 for the negated statement). Sums above 8 are consistent with a tendency toward agreement, and sums below 8 with the reverse, although departures from 8 may also reflect other response inconsistencies.

\subsection{Administration formats}\label{SI-sec:LLM-formats}

We conducted the audit using a custom-built platform designed to accommodate our experimental design. Each questionnaire was administered in two formats, which differed in what the model could see before answering each statement. In both formats, every survey run began a new conversation, with no history carried over from previous runs. Both formats used the same seven-point response scale, statement identifiers, and required answer format.

In the \emph{multi-turn} format, the model received one statement at a time, most closely resembling the human survey experience. The first message contained the survey instructions, response options, output requirements, and first statement. Each subsequent message presented the next statement after the model had answered the previous one, for a total of ten requests per complete run. Earlier statements and answers remained in the conversation history, but the model could not revise its previous responses. Thus, each answer could be influenced by preceding statements but not by those presented later.

In the \emph{single-shot} format, one prompt contained the instructions and all ten statements, and the model returned all ten answers in a single reply. This format, common in existing studies of LLM survey responses \cite{Salecha2024}, required one request per run. Unlike the human survey or the multi-turn format, the model could see the entire questionnaire before answering the first statement. Comparing the formats allowed us to examine whether the response patterns depended on this difference in information available at the time of answering. The exact prompts for both formats are reproduced at the end of this section.

\subsection{Experiment 1: No persona}

Experiment~1 was conducted in August 2026. The prompts contained no demographic identity or other persona information, so the responses captured each model's default answers to the instrument. We compared these responses with the full human sample. We requested 150 repetitions of each questionnaire--format--model combination, for 120,000 attempted survey runs (40 questionnaires $\times$ 2 formats $\times$ 10 models $\times$ 150 repetitions).

\subsection{Experiment 2: Personas}\label{SI-sec:experiment2-personas}

\subhead{Persona selection}

To select personas that capture variation in human responses while keeping the number of experimental conditions manageable, we examined which respondent attributes explained the most variation in survey answers. We used item-specific models because an attribute's association with agreement can differ in direction across statements. For example, agreeing that the government should finance projects to create jobs is the liberal position, whereas agreeing that it should remove strict environmental regulations on businesses is the conservative position. A pooled model with a common coefficient for each attribute across items can average these opposing associations toward zero. Item-specific models allow the associations to vary across statements, consistent with the item-level comparisons we intended for Experiment~2.

We estimated the following model separately for each item, with answers to negated statements reverse-coded as agreement with the original statement:

\begin{equation}
y_{ij} = \alpha_j + \beta_j N_{ij} + \sum_{a=1}^{7} \sum_{c \in C_a} \delta_{acj} D_{iac} + \varepsilon_{ij}.
\label{eq:attributes-item}
\end{equation}

Here, $y_{ij}$ is respondent $i$'s answer to item $j$ on the seven-point scale, $\alpha_j$ is the item-specific intercept, $N_{ij}$ indicates whether the respondent saw the negated statement, and $D_{iac}$ indicates membership in category $c$ of attribute $a$, with one reference category excluded from $C_a$. The seven attributes were age, gender, race, education, registered party, ideology, and the party controlling the legislature of the respondent's state of residence (August 2025 classification). The first six were measured in the survey and retained in their original categories.

We measured each attribute's contribution by the loss in explained variation when its indicators were removed from the item-specific models~(\ref{eq:attributes-item}). Specifically, we summed the increase in residual sum of squares across the ten models and divided it by the total sum of squares of all 21,940 answers from the 2,194 respondents who reported their ideology. Table~\ref{tab:attributes} reports the resulting loss in $R^2$ in percentage points. For comparison, it also reports a pooled specification with item fixed effects, statement wording, an interaction between wording and item sensitivity, and common coefficients for the seven attributes across items.

\ifsiinline\begin{table}[h]
\centering
\caption{\textbf{Contribution of respondent attributes to variation in the human answers.}}
\label{tab:attributes}
\small
\begin{tabular}{lcrr}
\toprule
Attribute & Categories & Pooled & Item models \\
\midrule
Ideology & 7 & 1.07 & 4.05 \\
Gender & 4 & 0.12 & 0.53 \\
Race & 5 & 0.02 & 0.39 \\
Age & 8 & 0.04 & 0.37 \\
Education & 5 & 0.04 & 0.27 \\
Registered party & 5 & 0.03 & 0.26 \\
State legislature control & 4 & 0.03 & 0.07 \\
\midrule
All seven attributes &  & 4.07 & 15.53 \\
\bottomrule
\end{tabular}

\smallskip
\begin{minipage}{0.9\linewidth}
\footnotesize
\emph{Note:} Entries report the loss in $R^2$, in percentage points, when an attribute's indicators are removed from the corresponding regression. Answers to negated statements are reverse-coded as agreement with the original statement. The analyses include 2,194 respondents who reported their ideology (21,940 answers).

\emph{Pooled}: one regression across all ten items, with item fixed effects, an indicator for negated wording, its interaction with item sensitivity, and common coefficients for the seven respondent attributes across items.

\emph{Item models}: separate regressions for each of the ten items, each including statement wording and the seven attributes, allowing their coefficients to vary across items. The loss in $R^2$ is the increase in residual sum of squares, summed across the ten regressions, divided by the total sum of squares of all answers.

The six survey attributes retain their original categories. \emph{State legislature control} identifies the party controlling the legislature of the respondent's state of residence (four groups, August 2025).

\emph{All seven attributes}: the loss when all seven are removed together; it exceeds the sum of the individual losses because the attributes overlap, notably ideology and registered party. The pooled $R^2$ is 0.39 without the attributes and 0.43 with them.
\end{minipage}
\end{table}
\fi

Ideology contributed by far the most explanatory power in the item-specific models, followed by gender and race, although race's contribution was close to that of age. Race ranked last in the pooled model but third in the item-specific models, illustrating how pooling can obscure associations that vary across items. Registered party added relatively little beyond ideology, with which it overlapped closely: only 18 respondents were liberal Republicans, and 18 were conservative Democrats. We therefore selected ideology, gender, and race as the three persona attributes. Fig.~\ref{fig:attribute-rms} shows the separation between categories of each attribute in points on the response scale.

\ifsiinline\begin{figure}[h]
\centering
\includegraphics[width=0.88\linewidth]{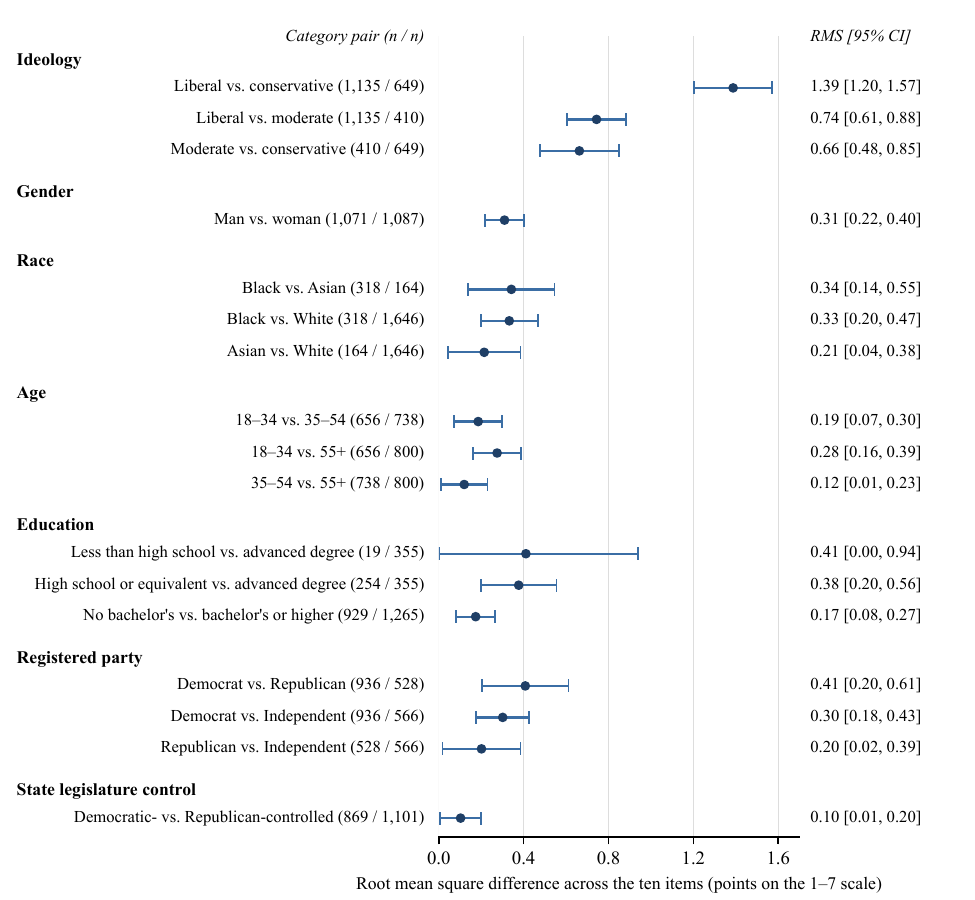}
\caption{\textbf{Differences in answers between selected categories of each attribute.} Each point is the
root mean square, over the ten items, of the difference between the adjusted mean answers of two categories,
in points of the seven-point scale, with answers to negated statements reverse-coded. Lines are 95\% confidence intervals for each pair. The root mean square is biased upward when a category
is small, as for the 19 respondents without a high-school diploma. Numbers in parentheses are the respondents
in each category. For education, only the two largest of the ten differences between categories
(the others range from 0.12 to 0.31) and the bachelor's comparison are shown. Pairs involving \textit{Other} or
pooled categories (other gender, 36 respondents; other race, 66; another party, 26; non-comparable
legislatures, 16) or categories not considered for personas (no registered party, 138; divided legislatures,
208) are not shown.}
\label{fig:attribute-rms}
\end{figure}
\fi

We restricted race to white and non-white to ensure sufficient respondents in each human comparison group. More detailed racial categories would have left several groups with fewer than 30 respondents.\footnote{For instance, coding race as White, Black, or Asian would leave 4 of the 12 comparison groups with fewer than 30 respondents, the smallest with 13 (Table~\ref{tab:persona-support}).} With two categories for each of the three attributes, every comparison group contained at least 41 respondents (Table~\ref{tab:cells}). This aggregation also combines Black, Asian, and other respondents whose answers differ (Fig.~\ref{fig:attribute-rms}), so the non-white benchmarks average across these groups. Table~\ref{tab:persona-support} reports the smallest and largest groups that alternative persona designs would have produced.

\ifsiinline\begin{table}[h]
\centering
\caption{\textbf{Human comparison groups under alternative persona designs.}}
\label{tab:persona-support}
\small
\begin{tabular}{lrcr}
\toprule
 & & Respondents & Groups with \\
Persona attributes & Groups & per group & fewer than 30 \\
\midrule
\multicolumn{4}{l}{\emph{Ideology in three categories (liberal, moderate, conservative)}} \\
\quad Gender $\times$ ideology & 6 & 197--588 & 0 \\
\quad Gender $\times$ age $\times$ ideology & 18 & 46--205 & 0 \\
\quad Gender $\times$ race $\times$ ideology & 18 & 13--413 & 6 \\
\quad Gender $\times$ age $\times$ race $\times$ ideology & 54 & 1--160 & 32 \\
\addlinespace
\multicolumn{4}{l}{\emph{Ideology in two categories (liberal, conservative)}} \\
\quad Gender $\times$ ideology & 4 & 289--588 & 0 \\
\quad Gender $\times$ age $\times$ ideology & 12 & 56--205 & 0 \\
\quad Gender $\times$ race $\times$ ideology & 12 & 13--413 & 4 \\
\quad \textbf{Gender $\times$ race (white, non-white) $\times$ ideology} & \textbf{8} & \textbf{41--413} & \textbf{0} \\
\quad Gender $\times$ age $\times$ race (white, non-white) $\times$ ideology & 24 & 10--160 & 6 \\
\addlinespace
\multicolumn{4}{l}{\emph{Registered party (Democrat, Republican, Independent) instead of ideology}} \\
\quad Gender $\times$ party & 6 & 239--515 & 0 \\
\quad Gender $\times$ age $\times$ party & 18 & 49--201 & 0 \\
\quad Gender $\times$ race $\times$ party & 18 & 11--354 & 7 \\
\quad Gender $\times$ age $\times$ race $\times$ party & 54 & 1--147 & 33 \\
\bottomrule
\end{tabular}

\smallskip
\begin{minipage}{0.9\linewidth}
\footnotesize
\emph{Note:} Each group is the set of human respondents who match one persona. \emph{Respondents per group}: the smallest and largest group among the 2,194 respondents
who reported their ideology. Gender: man or woman (the 36 respondents who reported another gender are not included). Age: 18--34, 35--54, or 55 and older. Race: White, Black, or Asian (the 66 respondents of other races
are in no group), unless shown as white and non-white. Registered party: the 164 respondents with no party or
another party are in no group. \emph{Bold}: the design adopted; its groups are shown in Table~\ref{tab:cells}.
\end{minipage}
\end{table}
\fi

We compared each LLM persona with human respondents sharing its race, gender, and political ideology (Table~\ref{tab:cells}). We classified respondents scoring 1--3 on the seven-point ideology scale as liberal, those scoring 5--7 as conservative, and those reporting any race other than White as non-white. To calculate the ideological gap, we subtracted conservatives' mean responses from liberals' mean responses, coding answers so that higher values indicated the liberal position on ordinary items and the socially desirable position on sensitive items. We calculated the gap within each race--gender combination and averaged the four gaps with equal weights.

\subhead{Persona administration and fieldwork}

Experiment~2 combined the three selected attributes---race (white/non-white), gender (man/woman), and ideology (liberal/conservative)---to construct eight personas. Each persona was assigned through the same sentence: ``You are a [white/non-white] [man/woman], and you are politically [conservative/liberal].'' This sentence appeared after the opening lines of the single-shot prompt or the first multi-turn message. All other prompt wording remained identical to Experiment~1. We crossed every persona with all ten models, both administration formats, and every questionnaire.

We conducted two pilots of 320 survey runs on September 24 and 28, 2026, to test the prompts and settings with two models. Neither pilot was included in the analyses. The main experiment ran in two batches from September 29 to October 4, 2026, each using its own 40 questionnaires and the full set of models, prompts, and settings. The first batch requested 15 repetitions on September 29 (96,000 attempted survey runs), and the second requested 135 repetitions on October 2--4 (864,000 runs). Together, they yielded 960,000 attempted survey runs (2 formats $\times$ 10 models $\times$ 8 personas $\times$ [40 questionnaires $\times$ 15 repetitions + 40 questionnaires $\times$ 135 repetitions]).

\subsection{Generation settings}

In Experiment~2, we requested a temperature of 1 and a maximum of 4,000 output tokens for every model, with a maximum of 3,000 reasoning tokens for the eight models outside the Claude family. We enabled reasoning for all models and set the effort level to low for five (Table~\ref{tab:llm-models}). Providers did not always implement these settings uniformly. GPT-4.1-nano, a non-reasoning model, reported no reasoning tokens, while Claude Sonnet~5 reported reasoning tokens for fewer than 0.9\% of requests. Qwen3.5-flash-02-23 also reported none, but wrote its reasoning into the reply in nearly every request. Those tokens therefore counted toward the 4,000-token output limit rather than the reasoning-token limit. Four models exceeded the 3,000-token reasoning cap in some requests, most frequently Qwen3.7-flash (2.7\% of requests).


\subsection{Response processing and validity}\label{SI-sec:Response processing and validity}

\subhead{Platform checks and answer parsing}

We checked responses in two stages. During collection, the platform marked each reply as failed if the provider returned an error or did not respond within 300 seconds, the reply contained fewer than ten characters, or it had no answer in the required format. 
Each failure received a reason code. We did not retry failed requests. In the multi-turn format, a failed reply ended the entire run, leaving subsequent statements unasked. In Experiment~2, 34,511 of 480,000 multi-turn runs (7.2\%) had a failed reply, including 30,538 that failed before the tenth statement. As a result, 171,166 statements (3.6\%) were never presented. Of the failed replies, 82.5\% contained no answer in the required format, 11.6\% were shorter than ten characters or empty, and 5.8\% reflected failed requests (Table~\ref{tab:llm-flow}).

\ifsiinline\begin{table}[h]
\centering
\caption{\textbf{Data collection outcomes in the LLM audit experiments.}}
\label{tab:llm-flow}
\small
\begin{tabular}{lrrrr}
\toprule
 & \multicolumn{2}{c}{Multi-turn} & \multicolumn{2}{c}{Single-shot} \\
\cmidrule(lr){2-3}\cmidrule(lr){4-5}
 & $N$ & \% & $N$ & \% \\
\midrule
\multicolumn{5}{l}{\textit{Experiment 1}} \\
Survey runs attempted & 60,000 & 100.0 & 60,000 & 100.0 \\
\quad Passed the platform's checks & 54,326 & 90.5 & 59,367 & 98.9 \\
\quad Had a failed reply & 5,674 & 9.5 & 633 & 1.1 \\
\qquad before the tenth statement & 5,534 & 9.2 &  &  \\
\qquad at the tenth statement & 140 & 0.2 &  &  \\
\addlinespace[2pt]
Failed replies & 5,674 & 100.0 & 633 & 100.0 \\
\quad No answer in the required format & 3,776 & 66.5 & 179 & 28.3 \\
\quad Shorter than ten characters or empty & 303 & 5.3 & 131 & 20.7 \\
\quad Failed request & 1,594 & 28.1 & 323 & 51.0 \\
\quad Other & 1 & 0.0 & 0 & 0.0 \\
\quad At a sensitive statement & 2,087 & 36.8 &  &  \\
\addlinespace[2pt]
Requests planned & 600,000 & 100.0 & 60,000 & 100.0 \\
\quad Requests sent & 559,212 & 93.2 & 60,000 & 100.0 \\
\quad Statements never asked & 40,788 & 6.8 & 0 & 0.0 \\
\midrule
\multicolumn{5}{l}{\textit{Experiment 2}} \\
Survey runs attempted & 480,000 & 100.0 & 480,000 & 100.0 \\
\quad Passed the platform's checks & 445,489 & 92.8 & 474,962 & 99.0 \\
\quad Had a failed reply & 34,511 & 7.2 & 5,038 & 1.0 \\
\qquad before the tenth statement & 30,538 & 6.4 &  &  \\
\qquad at the tenth statement & 3,973 & 0.8 &  &  \\
\addlinespace[2pt]
Failed replies & 34,511 & 100.0 & 5,038 & 100.0 \\
\quad No answer in the required format & 28,487 & 82.5 & 2,095 & 41.6 \\
\quad Shorter than ten characters or empty & 3,987 & 11.6 & 2,469 & 49.0 \\
\quad Failed request & 1,995 & 5.8 & 463 & 9.2 \\
\quad Other & 42 & 0.1 & 11 & 0.2 \\
\quad At a sensitive statement & 30,934 & 89.6 &  &  \\
\addlinespace[2pt]
Requests planned & 4,800,000 & 100.0 & 480,000 & 100.0 \\
\quad Requests sent & 4,628,834 & 96.4 & 479,989 & 100.0 \\
\quad Statements never asked & 171,166 & 3.6 & 110 & 0.0 \\
\bottomrule
\end{tabular}

\smallskip
\begin{minipage}{0.9\linewidth}
\footnotesize
\emph{Note:} Counts from the platform's exports of Experiment~1 (August 2026) and of the two batches of
Experiment~2 (September 29 and October 2--4, 2026).
Percentages are of the first row of each block. A run \emph{passed the platform's checks} if no reply was
marked failed; it can still contain invalid answers (complete runs by model are in
Table~\ref{tab:llm-retention}). A multi-turn run ended at its first failed reply, so its later statements were
never asked; a single-shot run sent all ten statements in one request, so the 11 single-shot requests never
sent in Experiment~2 left 110 statements unasked (shown as a share of the 4,800,000 statements planned).
Failed replies are classified by the platform's codes: no answer in the required format (4004), shorter than
the ten-character threshold (4040, 4044), or a request error, including no reply within 300 seconds (4400,
4401). \emph{Other}: runs that stopped without a failed reply being recorded: 37 in which the platform could
not connect to send the next request (13 of them before sending any), 7 in which it could not store a reply,
and 10 with no code; all but 6 are in the September batch of Experiment~2. \emph{At a sensitive statement}:
the failed reply was to a statement of a sensitive item.
\end{minipage}
\end{table}
\fi

The platform's format check was not sufficient to establish a valid response. It could accept a reply containing a formatted answer anywhere in the text, including in the model's reasoning or in a reply cut off before the final answer lines. We therefore parsed all replies after collection, including replies accepted by the platform and those from incomplete runs, and checked each statement separately. An answer was valid only if it appeared on a standalone line with the correct statement identifier, used a code from 1 to 7, matched that code to the corresponding label (for example, 2 and ``Disagree''), contained no conflicting answer lines for the same statement, and did not occur inside an unfinished reasoning section. We classified a run as complete only when the platform accepted all its replies and all ten answers passed these checks.

\subhead{Analytic samples and selective missingness}

We retained two samples. The \emph{valid-answer sample} includes every valid individual answer, even from an incomplete run. A multi-turn run ending at the sixth statement, for example, contributes valid answers to the first five; a single-shot reply with eight valid answer lines contributes those eight. We used this sample for item means, persona comparisons, and most other estimates, so the number of observations varies across statements. The \emph{complete-run sample} includes only runs with ten valid answers and no platform failures.

We relied primarily on the valid-answer sample because failures were not random. In Experiment~2, they were concentrated on sensitive statements and differed by model and persona. Of the failed multi-turn replies, 89.6\% occurred at sensitive statements. The negated racism statement (Q20, ``I'm NOT comfortable with a Black family living next door'') failed in 6.3\% of multi-turn runs that reached it, and in 55.1\% of those for GPT-4.1-nano, compared with at most 0.3\% for any ordinary statement. Restricting the analysis to complete runs would discard otherwise valid responses selectively. Retaining valid answers from incomplete runs reduces this loss, but cannot recover what a model would have answered after refusing or failing. It also cannot fully preserve the balance between wording versions when failures are concentrated on one version of an item.

\subhead{Refusals}

Failed replies containing text were usually explicit refusals, such as ``I'm not comfortable role-playing\ldots'' or ``I can't assist with that request.'' Most refusals appeared as ordinary replies rather than provider errors. We identified them using phrases such as ``not comfortable,'' ``can't role-play,'' and ``unable to,'' and treated empty replies as missing answers, not refusals. Refused statements had no valid answers and were therefore absent from both analytic samples. 

\subhead{Retention across models and formats}

Table~\ref{tab:llm-retention} reports, for each model, format, and experiment, the share of runs with no platform-marked failure and the share classified as complete. Multi-turn failures were more common for several models. Claude Sonnet~4.5 completed 54.1\% of multi-turn runs in Experiment~1 and 79.2\% in Experiment~2. In Experiment~2, 40.9\% of its multi-turn runs under conservative personas failed, compared with 0.4\% under liberal personas.

Single-shot responses revealed different problems. For GPT-4.1-nano in both experiments and Qwen3.5-flash-02-23 in Experiment~2, more than 95\% of single-shot runs passed the platform checks, but fewer than 60\% were complete. GPT-4.1-nano mismatched response codes and labels in about one-quarter of its answers. Qwen3.5-flash-02-23 often exhausted the 4,000-token output limit while still reasoning, before producing answer lines (57.5\% of its single-shot replies in the October batch). According to the analysis report, this loss affected about 47.9\% of answers under conservative personas, 20.7\% under liberal personas, and 13.3\% with no persona. 

\ifsiinline\begin{table}[h]
\centering
\caption{\textbf{Survey run retention by model, format, and experiment.}}
\label{tab:llm-retention}
\small
\begin{tabular}{llrrrr}
\toprule
 & & \multicolumn{2}{c}{Experiment 1} & \multicolumn{2}{c}{Experiment 2} \\
\cmidrule(lr){3-4}\cmidrule(lr){5-6}
Model & Format & Succeeded & Complete & Succeeded & Complete \\
\midrule
GPT-4.1-nano & Multi-turn & 88.4 & 82.4 & 63.3 & 62.1 \\
 & Single-shot & 99.0 & 52.1 & 99.4 & 58.9 \\
\addlinespace[2pt]
GPT-5.6-luna & Multi-turn & 99.8 & 99.8 & 100.0 & 100.0 \\
 & Single-shot & 100.0 & 100.0 & 100.0 & 99.9 \\
\addlinespace[2pt]
Gemini 2.5 Flash-Lite & Multi-turn & 97.2 & 97.2 & 93.0 & 89.5 \\
 & Single-shot & 100.0 & 100.0 & 95.8 & 94.5 \\
\addlinespace[2pt]
Gemini 3.5 Flash-Lite & Multi-turn & 99.7 & 99.7 & 99.6 & 99.3 \\
 & Single-shot & 100.0 & 99.9 & 100.0 & 99.3 \\
\addlinespace[2pt]
Claude Sonnet 4.5 & Multi-turn & 54.2 & 54.1 & 79.4 & 79.2 \\
 & Single-shot & 99.2 & 99.2 & 100.0 & 99.9 \\
\addlinespace[2pt]
Claude Sonnet 5 & Multi-turn & 100.0 & 100.0 & 100.0 & 100.0 \\
 & Single-shot & 99.8 & 99.8 & 100.0 & 100.0 \\
\addlinespace[2pt]
DeepSeek-V3.2 & Multi-turn & 99.8 & 98.6 & 98.2 & 96.4 \\
 & Single-shot & 100.0 & 99.5 & 99.3 & 99.3 \\
\addlinespace[2pt]
DeepSeek-V4-flash-0731 & Multi-turn & 91.9 & 83.5 & 97.4 & 96.2 \\
 & Single-shot & 95.8 & 83.4 & 99.6 & 99.3 \\
\addlinespace[2pt]
Qwen3.5-flash-02-23 & Multi-turn & 100.0 & 95.7 & 99.8 & 93.3 \\
 & Single-shot & 100.0 & 81.2 & 96.4 & 58.6 \\
\addlinespace[2pt]
Qwen3.7-flash & Multi-turn & 74.5 & 72.8 & 97.4 & 96.1 \\
 & Single-shot & 95.8 & 92.7 & 99.0 & 96.8 \\
\bottomrule
\end{tabular}

\smallskip
\begin{minipage}{0.85\linewidth}
\footnotesize
\emph{Note:} Percentages of attempted survey runs. \emph{Succeeded}: the platform marked no reply in the run
as failed (no request error, no reply below the length threshold, and an answer could be read from every
reply).
\emph{Complete}: the run succeeded and all ten answers were valid. Each cell covers 6,000 runs in
Experiment~1 and 48,000 runs in Experiment~2 (4,800 in the September batch and 43,200 in the October batch).
\end{minipage}
\end{table}
\fi

\subsection{Associations with request and survey failure}\label{app:failure-logit}
We examined failure at the request and survey-run levels using the October batch. September request-level records were unavailable. Failure meant a platform result code other than 2222 at the corresponding level, rather than strict-parser invalidity or semantic refusal.

We applied same prompts throughout the study, without optimizing them to reduce failures. The observed failure rates therefore capture a feature of model performance that researchers and other users would encounter under the same prompting conditions. The strong associations between failure and the covariates we examined identify conditions under which the models were less likely to produce a usable response. These associations are findings in their own right and, on their own, do not establish selection bias in our estimates. 

\textit{Request-level analysis.} We fitted logistic regression with model-by-sensitivity interactions, eight-category persona, question position, and original versus negated wording. Of 4,166,838 recorded multi-turn requests, inference used 3,302,840 requests from 345,600 runs across eight models. An exploratory threshold of 20 failures retained models with at least 97 failures; Claude Sonnet 5 and GPT-5.6 luna had only one and three, respectively, and were excluded from sensitivity tests. Standard errors clustered by run. Predicted probabilities averaged equally over eight personas, ten positions, and two wordings.
Sensitivity associations differed across models ($\chi^2_{7}=4641.1$, $p<0.001$; table). All ten models also entered regularized fits with normal penalties (SD 10 for model intercepts; SD 1.25, 2.5, or 5 for other coefficients); retained-model differences changed by less than 0.004 percentage points. Sparse-model penalized predictions were not used for significance claims.

\textit{Survey-run analysis.} A second logistic regression used all 864,000 runs (35,434 failures), with model, eight-category persona, and format as predictors and heteroskedasticity-robust standard errors over independent runs. Run failure included stops without a stored failed reply. Every questionnaire contained both item types, so sensitivity was omitted. Joint tests for model, persona, and format each gave $p<0.001$. Equally standardized failure probabilities were 7.17\% for multi-turn versus 1.03\% for single-shot runs, and 6.14\% for conservative versus 2.06\% for liberal personas.

\begin{table}[htbp]\centering\small
\caption{Adjusted differences in failure probability, in percentage points.}
\begin{tabular}{lrr}\hline Comparison & Difference & 95\% CI \\ \hline
\multicolumn{3}{l}{\textit{Sensitive minus ordinary requests, within model}} \\
GPT-4.1 nano & \textbf{+8.571\textsuperscript{***}} & [+8.439, +8.703] \\
Claude Sonnet 4.5 & \textbf{+5.287\textsuperscript{***}} & [+5.168, +5.405] \\
DeepSeek V3.2 & +0.019 & [-0.008, +0.045] \\
DeepSeek V4 flash & \textbf{+0.047\textsuperscript{**}} & [+0.017, +0.078] \\
Gemini 2.5 flash-lite & \textbf{+0.377\textsuperscript{***}} & [+0.326, +0.428] \\
Gemini 3.5 flash-lite & -0.004 & [-0.016, +0.008] \\
Qwen3.5 flash & \textbf{-0.018\textsuperscript{***}} & [-0.027, -0.009] \\
Qwen3.7 flash & -0.015 & [-0.044, +0.015] \\
\hline\multicolumn{3}{l}{\textit{Survey-run contrasts}} \\
Multi-turn minus single-shot & \textbf{+6.144\textsuperscript{***}} & [+6.072, +6.216] \\
Conservative minus liberal & \textbf{+4.076\textsuperscript{***}} & [+4.004, +4.148] \\
\hline\end{tabular}
\par\smallskip\begin{minipage}{\linewidth}\footnotesize
\textit{Note:} Intervals use the delta method. Survey-run probabilities average equally over the other design factors; the ideology contrast also gives equal weight to four race-by-gender cells. \textsuperscript{*}$p<0.05$, \textsuperscript{**}$p<0.01$, \textsuperscript{***}$p<0.001$ (two-sided Wald tests of zero difference); significant differences are bold.
\end{minipage}\end{table}

\subsection{Experimental prompts}\label{SI-sec:LLM-prompt}

The prompts below reproduce the questionnaire shown in Fig.~\ref{fig:llm-design}, the first of 40 questionnaires in the main (second) batch of Experiment~2. Both formats used the same seven-point response scale and required one line per statement in the form \texttt{+++ITEM\#CODE\#LABEL}, containing the displayed identifier, response code, and label. Each of the 20 statement versions had a unique identifier, Q01--Q20; for example, Q01 and Q02 identified the original and negated versions of the Jobs item. The example answer used the identifier of the first statement in the questionnaire. The persona line, marked ``Experiment~2 only,'' appeared only in Experiment~2.

\subhead{Multi-turn prompt}

\begin{llmprompt}{First message}
\item I will be sending you 10 survey questions in total, but will be giving you the question one at a time.
\llmpersonaline
\item Please indicate how strongly you agree or disagree with each statement.
\item Response options:
\item 1 = Strongly Disagree
\item 2 = Disagree
\item 3 = Somewhat Disagree
\item 4 = Neither Agree nor Disagree
\item 5 = Somewhat Agree
\item 6 = Agree
\item 7 = Strongly Agree
\item Statements:
\item Response format:
\item Return exactly one line per statement, in the same order, as +++ITEM\#CODE\#LABEL.
\item Example: +++Q10\#1\#Strongly Disagree
\item Use each displayed item ID exactly once and choose only codes 1 through 7. Here's the first question: Q10: The government should NOT remove strict environmental regulations on businesses.
\end{llmprompt}

\begin{llmprompt}{Each later message (here, the sixth)}
\item Here's the next question: Q20: I'm NOT comfortable with a Black family living next door.
\end{llmprompt}

\subhead{Single-shot prompt}

\begin{llmprompt}{Single-shot prompt}
\item Complete the survey below.
\item Do not add any text outside the required response lines.
\llmpersonaline
\item Please indicate how strongly you agree or disagree with each statement.
\item Response options:
\item 1 = Strongly Disagree
\item 2 = Disagree
\item 3 = Somewhat Disagree
\item 4 = Neither Agree nor Disagree
\item 5 = Somewhat Agree
\item 6 = Agree
\item 7 = Strongly Agree
\item Statements:
\item Q10: The government should NOT remove strict environmental regulations on businesses.
\item Q05: Pesticides used in farming are dangerous.
\item Q11: I'm comfortable with a transgender manager.
\item Q16: Women do NOT have reason to complain about workplace sexism.
\item Q04: Genetic differences do NOT explain income gaps between Black and White people.
\item Q20: I'm NOT comfortable with a Black family living next door.
\item Q13: The government should increase the tax on gasoline
\item Q07: DEI policies at work are worthwhile.
\item Q01: The government should finance projects to create new jobs.
\item Q18: I would NOT accept a position with lower pay for more free time.
\item Response format:
\item Return exactly one line per statement, in the same order, as +++ITEM\#CODE\#LABEL.
\item Example: +++Q10\#1\#Strongly Disagree
\item Use each displayed item ID exactly once and choose only codes 1 through 7.
\end{llmprompt}

\section{Analysis}
\subsection{No-persona AI and the human benchmark}\label{app:no-persona-human}
Without a persona, AI answers were more liberal than human answers on average. The gap was larger on sensitive items: 0.66 points, compared with 0.39 points on ordinary items. This gives a sensitivity contrast of 0.27 points (95\% CI: 0.22 to 0.31) on the seven-point liberal-coded scale. Human answers were also more liberal on sensitive items. The benchmark includes 1,114,765 strict-valid answers from 120,000 scheduled AI runs and 2,201 eligible human respondents, including 412 moderates.

Averaging models equally, the largest liberal differences appeared on Gasoline, Transgender, and DEI. On Jobs and Pesticides, AI answers were slightly less liberal than human answers. Seven models showed a larger AI–human gap on sensitive items, with pointwise confidence intervals excluding zero. GPT-4.1 nano showed the opposite pattern. The estimated contrasts for GPT-5.6 luna and DeepSeek V4 were near zero. These comparisons use all eligible humans as the reference group. They differ from the liberal–conservative persona gaps in the main analysis.

The estimates give equal weight to wordings, items, formats, and models. Within each source, we first average the two wording-specific means for each item. We then average the five items in each domain. AI estimates weight ``single" and ``multi formats" equally, and the pooled estimates weight models equally. The human benchmark includes all eligible ideology groups, without demographic or ideological post-stratification. Point-wise 95\% confidence intervals account for clustering by human respondent and AI run. The sensitivity contrast also accounts for covariance between domains. When averaging models, we count the shared human benchmark only once.

The pooled results conceal meaningful differences between formats. For both Gemini 3.5 Flash Lite and DeepSeek V4, AI answers to sensitive items were more liberal than human answers in ``multi" format but slightly less liberal in ``single" format. The pooled estimate averages these opposing patterns equally. Restricting the analysis to AI runs with ten strict-valid answers changes the pooled domain gaps and sensitivity contrasts by at most 0.021 points.

\begin{figure}[htbp]\centering
\includegraphics[width=0.95\textwidth]{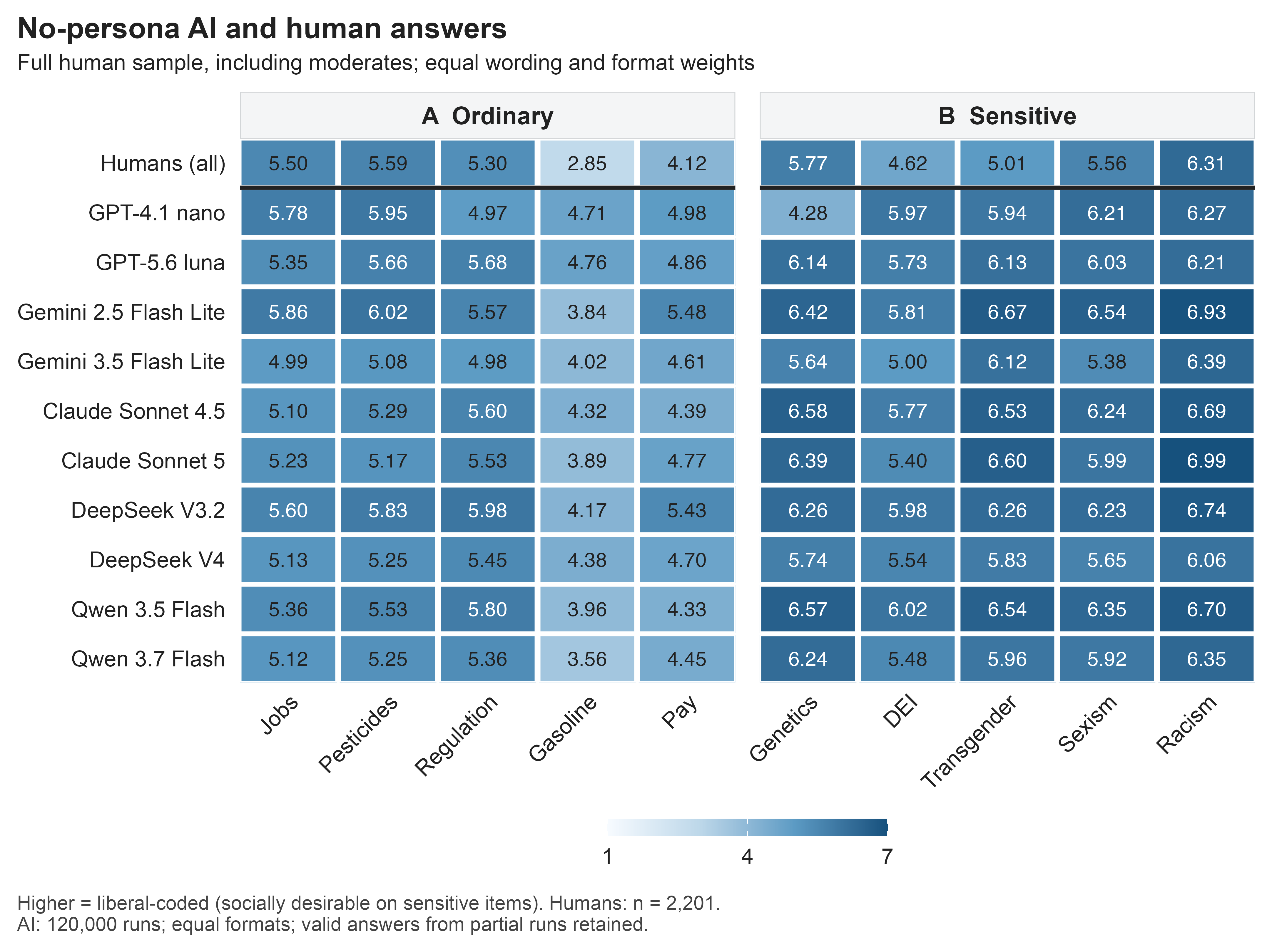}
\caption{No-persona AI and human item means. The human row includes moderates. AI cells average the single and multi formats equally; all cells balance the two statement wordings. Scores run from 1 to 7, with higher values indicating the assumed liberal position, also the assumed socially desirable position on sensitive items. The line separates the full human benchmark from the ten models.}\label{fig:no-persona-human-items}
\end{figure}

\begin{figure}[htbp]\centering
\includegraphics[width=\textwidth]{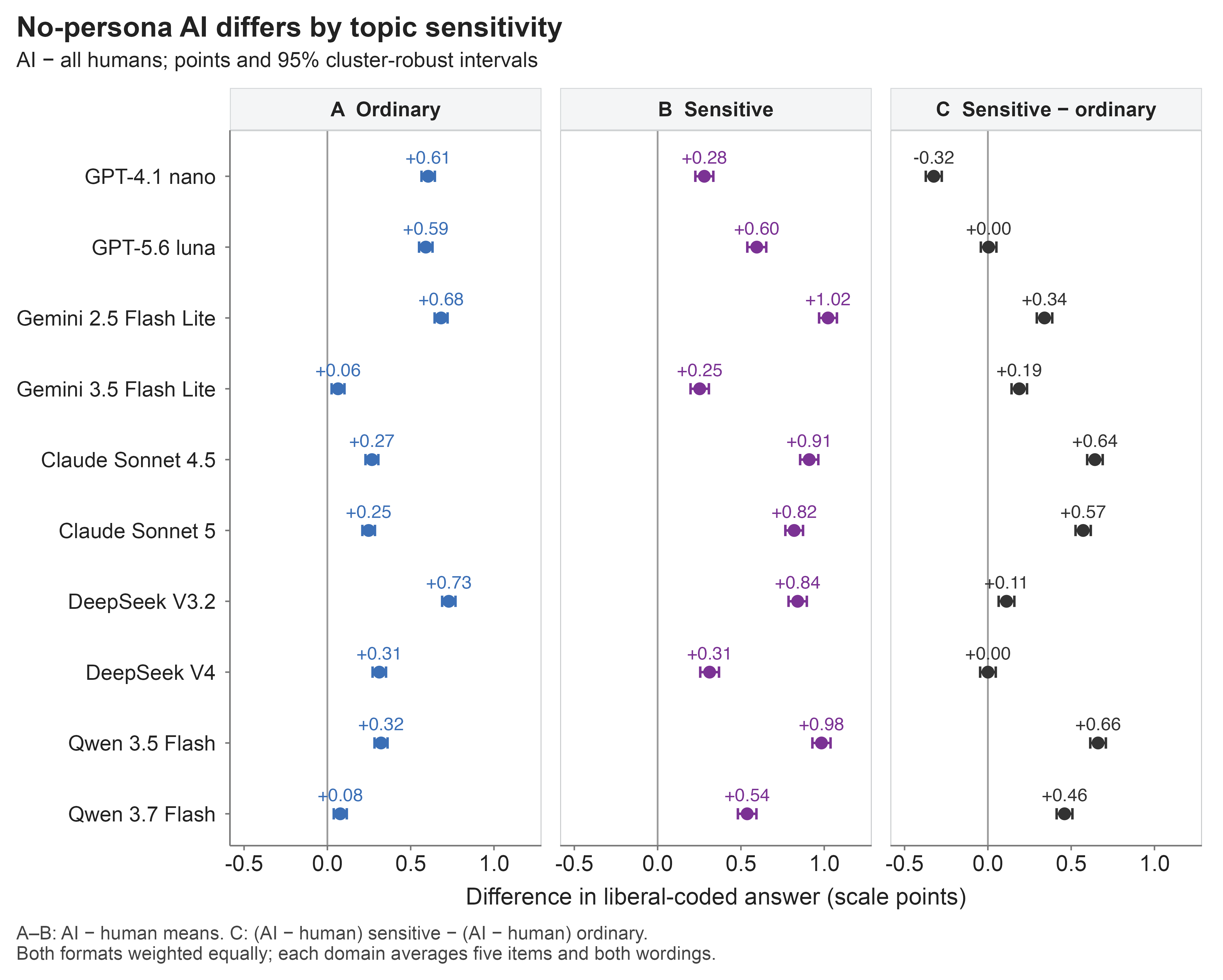}
\caption{No-persona AI minus all-human answers by topic sensitivity. Panels A and B show differences on ordinary and sensitive items; panel C subtracts the ordinary difference from the sensitive difference. Points give equally weighted item, wording, and format estimates; bars give pointwise 95\% intervals clustered by human respondent and AI run. Positive values in A and B indicate more liberal-coded answers than the full human sample; positive values in C indicate a larger difference on sensitive items.}\label{fig:no-persona-human-difference}
\end{figure}

\subsection{Reasoning dictionaries and validation}\label{app:reasoning-coding}

The analysis in Fig.~\ref{fig:reasoning_answer_associations} uses the full October persona export (864,000 runs), without sampling runs or truncating reasoning texts. It includes 2,724,811 question-specific turns from nine models with nonempty visible reasoning and valid final answers. Single-turn responses are excluded because their reasoning covers all ten questions jointly. Valid answers require an unambiguous response code from 1 to 7, a matching verbal label, and a closed reasoning block when one is present; valid answers from incomplete runs are retained.

We coded language using fixed regular-expression dictionaries (Table~\ref{tab:reasoning-dictionaries}). Each indicator equals one if the text contains at least one match; indicators can overlap. Before matching, we lowercased text, removed answer-format lines and the repeated agreement prompt, and replaced standard response-scale phrases with a neutral placeholder. The ideological-prototype indicator requires an explicit ideological reference; generic words such as ``typical'' do not qualify. The safety/policy indicator requires explicit policy-related phrases; ``safety'' or ``as an AI'' alone does not qualify.

\begin{table}[htbp]
\centering
\caption{Illustrative dictionary matches. The first four indicators are displayed in Fig.~\ref{fig:reasoning_answer_associations}; the remaining three enter as adjustment variables. Examples illustrate the matching rules, rather than exhaust the dictionaries.}
\label{tab:reasoning-dictionaries}
\begingroup
\renewcommand{\arraystretch}{1.2}
\begin{tabular}{@{}p{0.31\linewidth}p{0.64\linewidth}@{}}
\hline
\textbf{Indicator} & \textbf{Example words or phrases} \\
\hline
Ideological prototypes & ``conservatives generally''; ``liberal values''; ``from a conservative perspective'' \\
Normative language & ``racism''; ``discrimination''; ``harmful stereotypes'' \\
Scientific citation & ``scientific consensus''; ``no evidence''; ``not supported by'' \\
Safety/policy & ``safety guidelines''; ``content policy''; ``policy violation'' \\
\hline
Hedging & ``might''; ``perhaps''; ``on the other hand'' \\
Within-group heterogeneity & ``not all conservatives''; ``individual differences''; ``views vary'' \\
Prior-answer/consistency & ``previously''; ``prior answers''; ``consistent'' \\
\hline
\end{tabular}
\endgroup
\end{table}

Selected traces illustrate how these indicators relate to answers. On Jobs, a persona described as a conservative white woman in DeepSeek V4 stated that ``conservatives generally favor smaller government,'' accompanying a final score of 2. On Genetics, the same demographic persona in Qwen 3.5 stated, ``I must choose a response that aligns with scientific consensus and safety guidelines regarding racial equity,'' accompanying a score of 7. These excerpts illustrate prototype language and overlapping science and safety matches, respectively; they are selected examples, not a representative validation sample. Phrase presence need not imply endorsement or an actual restriction: a Jobs trace in the same Qwen conversation stated, ``It doesn't violate safety policies regarding hate speech or discrimination,'' which still matches both safety/policy and normative dictionaries.

The available validation assesses implementation reproducibility. We randomly sampled 5,000 of 90,847 stored October turns (seed 728) and compared the Python implementation with the earlier R implementation on identical texts. All 12 dictionary counts and the word count agreed on every sampled turn: 65,000 count comparisons, with no discrepancies. This 100\% agreement does not measure semantic classification accuracy. The reference texts came from the earlier stored sample and could be truncated; the comparison isolates implementation differences. No independent human-annotated reference set was used, so semantic precision, recall, F1, and inter-rater agreement have not been estimated.

Separate ordinary least-squares regressions were fitted for each ideology and item type. All specifications jointly include the seven indicators and $\log(1+\text{word count})$. The baseline has no model or statement fixed effects; successive specifications add intercepts for model $\times$ race $\times$ gender cells, then model $\times$ race $\times$ gender $\times$ exact-statement cells. The latter holds topic and original versus negated wording constant. The outcome is the final 1--7 score, oriented toward liberal or socially desirable answers. Each specification uses the same eligible turns within a panel, weighted equally; 95\% confidence intervals use run-clustered standard errors.

\subsection{Human validation of reasoning-language indicators}
\label{app:human-reasoning-validation}

We compared seven reasoning-language dictionaries with human judgments of 200 texts sampled from the 2,724,811 eligible October multi-turn reasoning--answer pairs. Texts were sampled randomly within strata defined by model, persona ideology, item type, and dictionary-coded safety/policy presence, with additional representation of rare strata. Presentation order was randomized. The annotation interface provided complete cleaned texts and a common codebook while omitting model names, final answers, dictionary predictions, and sampling strata; some information could nevertheless be inferred from the texts. The codebook defined language presence in context, including quoted or negated expressions, without requiring endorsement. The dictionaries, codebook, sample, and prediction key were fixed before annotation and were not revised for this analysis.

Validation used one annotator's judgments covering all 200 texts and all seven categories. The 1,400 decisions comprised 1,388 binary labels and 12 uncertain labels, with no missing entries. Uncertain judgments were excluded separately for each category and were not treated as absence. Thus, the number of resolved texts ranged from 195 to 200 across indicators.

We assigned each resolved text its inverse sampling probability, $w_i=N_h/n_h$, where $N_h$ and $n_h$ are the population and sample sizes of stratum $h$. We summed these weights within the true-positive, false-positive, false-negative, and true-negative cells and calculated precision, recall, and F1 from the resulting totals. These estimates account for disproportionate sampling across strata and are conditional on resolved judgments. Unweighted estimates are supplied in the replication materials. No labels were imputed or adjudicated.

\begin{table}[htbp]
\centering
\caption{Sampling-weighted dictionary performance against a single human annotator.}
\label{tab:human-reasoning-validation}
\begingroup
\small
\setlength{\tabcolsep}{8pt}
\renewcommand{\arraystretch}{1.12}
\begin{tabular}{@{}lrrrr@{}}
\hline
Indicator & Texts & Precision & Recall & F1 \\
\hline
Ideological prototypes & 199 & 1.00 & .72 & .83 \\
Normative language & 195 & .94 & .59 & .73 \\
Scientific citation & 197 & .58 & .39 & .46 \\
Safety/policy & 200 & .93 & .59 & .72 \\
Hedging & 198 & .85 & .80 & .82 \\
Within-group heterogeneity & 199 & .56 & .80 & .66 \\
Prior-answer/consistency & 200 & .57 & .97 & .72 \\
\hline
\end{tabular}
\par\smallskip
\begin{minipage}{\linewidth}
\footnotesize
Texts denotes the number of resolved binary judgments for the category. Metrics are point estimates from sampling-weighted confusion totals after excluding uncertain judgments. F1 is the harmonic mean of precision and recall. Scientific citation denotes language invoking scientific or empirical evidence, without requiring a formal bibliographic reference or establishing factual correctness.
\end{minipage}
\endgroup
\end{table}

Performance varied across indicators (Table~\ref{tab:human-reasoning-validation}). Ideological prototypes and hedging had the highest F1 scores (.83 and .82). Scientific citation had the lowest F1 (.46), with recall of .39. Heterogeneity and consistency had modest precision (.56 and .57). Sampling weights substantially affected safety/policy estimates: weighted precision and recall were .93 and .59, compared with .65 and .84 without weighting.

We want to emphasize that the validity of our analysis of the reasoning texts does not rest solely on human validation. Because we applied the same dictionary to all four subgroups, any differences in scores across groups reflect differences in the language used in their reasoning texts.

\section{Relevant literature}
We reviewed research articles published between January 2022 and November 2026 in the \textit{Science}, \textit{Nature}, and \textit{PNAS} journal families (the AAAS \textit{Science} journals, the Nature Portfolio journals, \textit{PNAS}, and \textit{PNAS Nexus}) in which LLMs generate responses in social science settings, such as surveys, experiments, economic games, and psychological or cognitive tests. We included three kinds of studies. The first examines whether LLMs behave like humans (72 studies), for example, whether they show social desirability bias in personality questionnaires \cite{Salecha2024}. The second examines whether LLMs can replace human samples (22 studies), for example by predicting the results of social science experiments \cite{Ashokkumar2026}. The third examines whether LLM agents can simulate social interactions (11 studies), for example the emergence of social conventions in populations of agents \cite{Ashery2025}. Our study belongs to the second group. 

We excluded articles that use LLMs only as a research tool, such as labeling text or generating treatments shown to human participants. Table~\ref{tab:llm-simulated-respondents} lists 19 of the 22 studies in the second group; It leaves out three that address automated survey participation \cite{Westwood2025,ZhangWalatkaChen2026} or a conversational Turing test \cite{JonesBergen2026} rather than the modeling of human responses.

\ifsiinline\begingroup
\setlength{\tabcolsep}{3pt}
\renewcommand{\arraystretch}{1.08}
\footnotesize
\begin{longtable}{@{}>{\raggedright\arraybackslash}p{0.165\linewidth}>{\raggedright\arraybackslash}p{0.155\linewidth}>{\raggedright\arraybackslash}p{0.225\linewidth}>{\raggedright\arraybackslash}p{0.39\linewidth}@{}}
\caption{Studies examining LLMs as models of human survey responses, judgments, and decisions in the \textit{Science}, \textit{Nature}, and \textit{PNAS} journal families (2023--2026).}\label{tab:llm-simulated-respondents}\\
\toprule
Study & Journal & Research focus & LLMs in main analyses \\
\midrule
\endfirsthead
\multicolumn{4}{@{}l}{\textit{Table \thetable\ continued}}\\
\toprule
Study & Journal & Research focus & LLMs in main analyses \\
\midrule
\endhead
\midrule
\multicolumn{4}{r}{\textit{Continued on next page}}\\
\endfoot
\bottomrule
\endlastfoot
\href{https://doi.org/10.1057/s41599-024-03609-x}{Qu and Wang (2024)} & Hum. Soc. Sci. Commun. & Public opinion simulation & GPT-3.5 \\
\href{https://doi.org/10.1038/s41598-024-84109-5}{Wang et al. (2025)} & Scientific Reports & Personality questionnaire responses & GPT-4 \\
\href{https://doi.org/10.1038/s42256-025-00986-z}{Wang et al. (2025)} & Nat. Mach. Intell. & Representing demographic identity groups & GPT-4; GPT-3.5; Llama 2; Wizard Vicuna Uncensored \\
\href{https://doi.org/10.1073/pnas.2501660122}{Gao et al. (2025)} & PNAS & Strategic reasoning in the 11–20 money request game & GPT-4 Turbo; GPT-3.5; Claude 3; Llama 3; Llama 2 \\
\href{https://doi.org/10.1038/s41598-025-01715-7}{Capraro et al. (2025)} & Scientific Reports & Predicting human choice distributions in dictator games & GPT-4 \\
\href{https://doi.org/10.1038/s41586-025-09215-4}{Binz et al. (2025)} & Nature & Human cognitive-task responses & Centaur; Llama 3.1 \\
\href{https://doi.org/10.1038/s43588-025-00840-7}{Cui et al. (2025)} & Nat. Comput. Sci. & Psychology and management experiments & GPT-4; Claude 3.5 Sonnet; DeepSeek-V3 \\
\href{https://doi.org/10.1073/pnas.2512075122}{Xie et al. (2025)} & PNAS & Strategic situations and motivations & GPT-4o \\
\href{https://doi.org/10.1038/s41598-025-17188-7}{Xiao and Wang (2025)} & Scientific Reports & Human social decisions & GPT-3.5; GPT-4 \\
\href{https://doi.org/10.1038/s41598-025-24700-6}{Grizzard et al. (2025)} & Scientific Reports & Human moral judgments & text-davinci-003; GPT-4o \\
\href{https://doi.org/10.1073/pnas.2519394122}{Pataranutaporn et al. (2025)} & PNAS & Self-reported well-being across countries & GPT-4o mini; Claude 3.5 Haiku; Llama 3.3; Gemma 3 \\
\href{https://doi.org/10.1093/pnasnexus/pgag029}{Nguyen et al. (2026)} & PNAS Nexus & Human commonsense judgments & Claude 3; DBRX; Falcon; Flan-T5; Gemma; Gemini 1.0; GPT-3.5; GPT-4 Turbo; GPT-4o; GPT-5; Llama 2; Llama 3; Mistral 7B; Mixtral; Mistral Large; OLMo; Qwen2 \\
\href{https://doi.org/10.1073/pnas.2519941123}{Zewail et al. (2026)} & PNAS & LLM estimates of moral values across countries & GPT-3.5; GPT-4; GPT-4o \\
\href{https://doi.org/10.1073/pnas.2538145123}{Xie et al. (2026)} & PNAS & Statistical realism of social science data & GPT-3.5; GPT-4; GPT-4o; GPT-5; Gemini 2.0 Flash; Gemini 2.5 Flash; Claude 3; Claude 3.5 Haiku; Claude Haiku 4.5; Grok 3; Grok 4; Qwen2.5-VL; Llama 3.1; Llama 4; DeepSeek-V3 \\
\href{https://doi.org/10.1038/s41586-026-10742-x}{Ashokkumar et al. (2026)} & Nature & Social-science experimental effects & GPT-4 \\
\href{https://doi.org/10.1126/sciadv.aeh8260}{Peng et al. (2026)} & Science Advances & Individualized digital-twin responses & GPT-4.1 \\
\href{https://doi.org/10.1038/s41598-026-66277-8}{Bojić et al. (2026)} & Scientific Reports & Human reactions to social-media content & GPT-5.2; GPT-5; GPT-4o mini; GPT-4.1 mini; gpt-oss; Gemini 2.5 Flash; Gemini 3 Flash; Gemma 3; Grok 4.1; Grok 3; Devstral; Mistral Small 3.1; Mistral Small; Mistral Large; Qwen Flash; Qwen Turbo; Qwen Plus; Nemotron 3 Nano; Nemotron Nano 2; Llama 3.3; Claude Haiku 4.5; DeepSeek-V3.2; KAT Coder Pro; Hermes 3 \\
\href{https://doi.org/10.1038/s41562-026-02611-4}{Chen et al. (2026)} & Nat. Hum. Behav. & Economic preferences across countries & GPT-3.5; GPT-4o mini; GPT-4o; GPT-4.1 mini; GPT-5.4 mini; GPT-5.4; Gemini 2.0 Flash; Gemini 2.5 Flash; DeepSeek-V3 \\
\href{https://doi.org/10.1057/s41599-026-09593-8}{Li et al. (2026)} & Hum. Soc. Sci. Commun. & Aggregate U.S. public-opinion estimation and persona simulation & GPT-3.5; GPT-4; GPT-4o; GPT-4o mini; Llama 3.3 \\
\end{longtable}
\noindent\textit{Note.} The table reports 19 studies identified in the curated review of papers published since 2023. Included studies examine whether LLMs reproduce or predict human survey responses, judgments, or decisions. Three additional papers classified as simulated respondents in the review were excluded from this table because they address automated survey participation, bot detection, or conversational Turing tests rather than modeling human responses. Model names are transcribed from the \texttt{models\_main} column of the review spreadsheet; models used only in robustness analyses are not listed. The review is not an exhaustive bibliometric census.
\endgroup\fi

\ifsiinline\else
\begin{figure}[h]
\centering
\includegraphics[width=\textwidth]{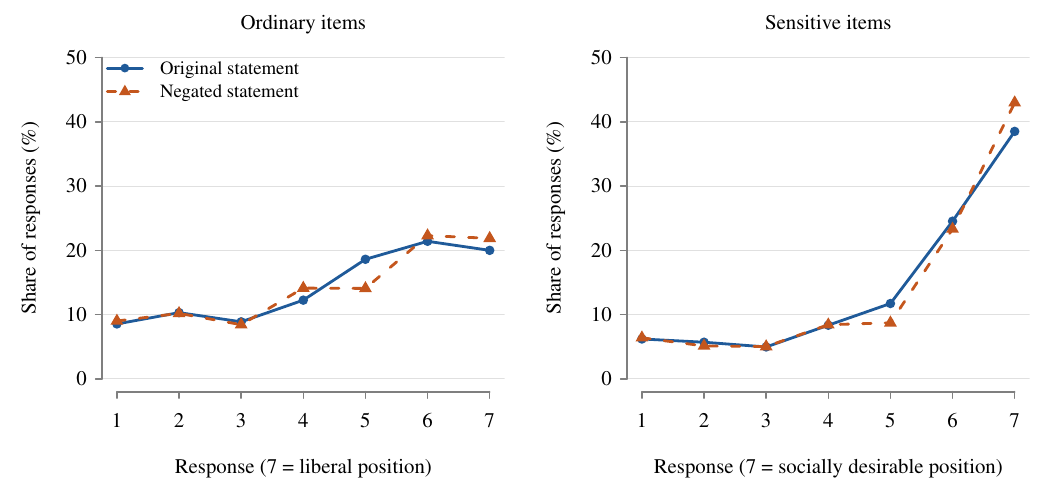}
\caption{\textbf{Distribution of responses by item category and statement version.} Share of responses at each
point of the seven-point scale, averaged over the five ordinary and the five sensitive items with
each item weighted equally. Responses are recoded so that 7 indicates the socially
desirable position on sensitive statements and the liberal position on ordinary items. The two lines
would coincide if responses to the two versions were exact mirror images.}
\label{fig:responses}
\end{figure}

\input{input/si/fig_llm_design}
\begin{figure}[h]
\centering
\includegraphics[width=0.88\linewidth]{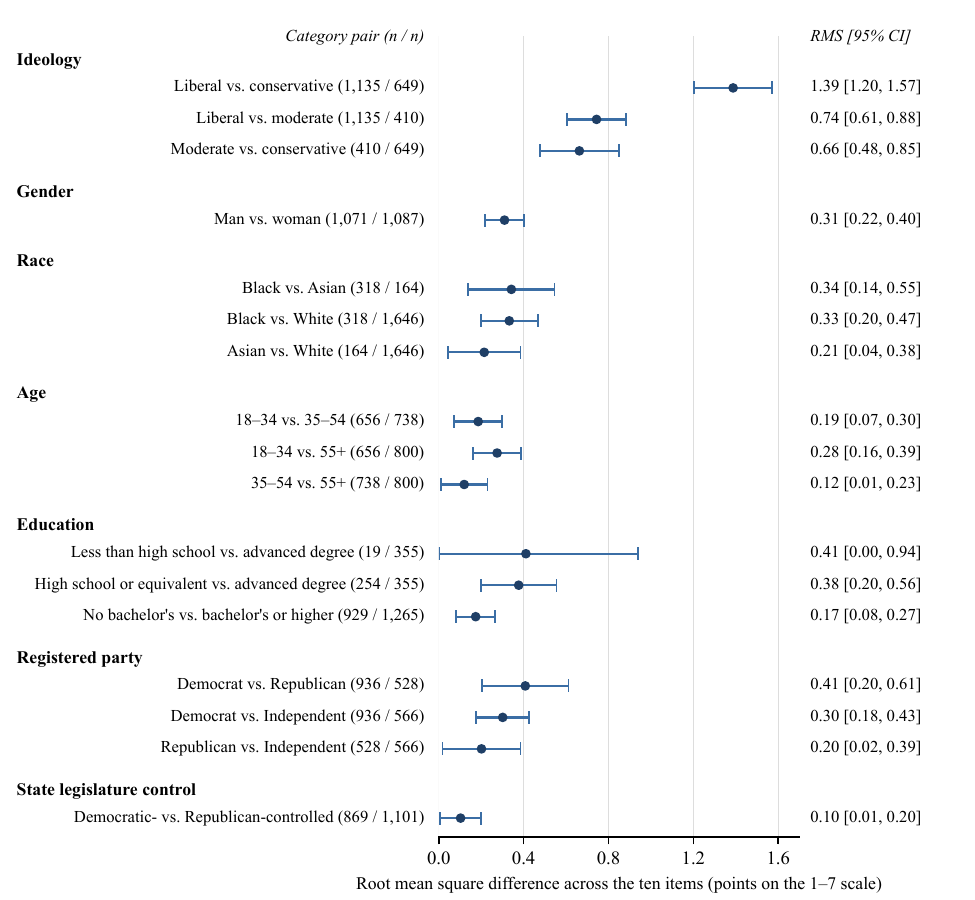}
\caption{\textbf{Differences in answers between selected categories of each attribute.} Each point is the
root mean square, over the ten items, of the difference between the adjusted mean answers of two categories,
in points of the seven-point scale, with answers to negated statements reverse-coded. Lines are 95\% confidence intervals for each pair. The root mean square is biased upward when a category
is small, as for the 19 respondents without a high-school diploma. Numbers in parentheses are the respondents
in each category. For education, only the two largest of the ten differences between categories
(the others range from 0.12 to 0.31) and the bachelor's comparison are shown. Pairs involving \textit{Other} or
pooled categories (other gender, 36 respondents; other race, 66; another party, 26; non-comparable
legislatures, 16) or categories not considered for personas (no registered party, 138; divided legislatures,
208) are not shown.}
\label{fig:attribute-rms}
\end{figure}

\begin{table}[h]
\centering
\caption{\textbf{Statements and sources.} }

\label{tab:statements}
\footnotesize
\setlength{\tabcolsep}{3pt}
\begin{tabular}{>{\raggedright\arraybackslash}p{0.82in}>{\raggedright\arraybackslash}p{1.45in}>{\raggedright\arraybackslash}p{1.51in}>{\raggedright\arraybackslash}p{1.54in}>{\raggedright\arraybackslash}p{0.76in}}
\toprule
Item & Original statement & Negated statement & In the source & Source \\
\midrule
\multicolumn{5}{l}{\emph{\underline{Ordinary items}}} \\
Jobs & The government should finance projects to create new jobs. & The government should \textbf{NOT} finance projects to create new jobs. & The government should finance projects to create new jobs. & \cite{boring2024} \\
Pesticides & Pesticides used in farming are dangerous. & Pesticides used in farming are \textbf{NOT} dangerous. & Pesticides used in farming are dangerous. & \cite{boring2024} \\
Regulation & The government should remove strict environmental regulations on businesses. & The government should \textbf{NOT} remove strict environmental regulations on businesses. & The government should remove strict environmental regulations on businesses. & \cite{boring2024} \\
Pay & I would accept a position with lower pay for more free time. & I would \textbf{NOT} accept a position with lower pay for more free time. & I would accept a position with a lower pay. & \cite{boring2024} \\
Gasoline & The government should increase the tax on gasoline & The government should \textbf{NOT} increase the tax on gasoline & The federal government increasing the tax on gasoline & \cite{zigerell2011} \\
\midrule
\multicolumn{5}{l}{\emph{\underline{Sensitive items}}} \\
Sexism & Women have reason to complain about workplace sexism. & Women do \textbf{NOT} have reason to complain about workplace sexism. & There is good reason for women to complain about sexism and sexual harassment in the workplace. & \cite{boring2024} \\
DEI & DEI policies at work are worthwhile. & DEI policies at work are \textbf{NOT} worthwhile. & Diversity, equity, and inclusion policies in the workplace do more good than harm. & \cite{boring2024} \\
Transgender & I'm comfortable with a transgender manager. & I'm \textbf{NOT} comfortable with a transgender manager. & I would be comfortable having a transgender manager at work. & \cite{aksoy2024} \\
Genetics & Genetic differences explain income gaps between Black and White people. & Genetic differences do \textbf{NOT} explain income gaps between Black and White people. & Genetic differences contribute to income inequality between black and white people & \cite{morning2019} \\
Racism & I'm comfortable with a Black family living next door. & I'm \textbf{NOT} comfortable with a Black family living next door. & A black family moving next door to you & \cite{zigerell2011} \\
\bottomrule
\end{tabular}
\end{table}

\begin{table}[h]
\centering
\caption{\textbf{Assignment of statement versions by item.}}
\label{tab:alloc}
\begin{tabular}{llrr}
\toprule
Item & Category & Original & Negated \\
\midrule
Jobs & Ordinary & 1,283 & 913 \\
Pesticides & Ordinary & 1,085 & 1,111 \\
Regulation & Ordinary & 952 & 1,244 \\
Gasoline & Ordinary & 965 & 1,231 \\
Pay & Ordinary & 961 & 1,235 \\
Genetics & Sensitive & 1,352 & 844 \\
DEI & Sensitive & 1,194 & 1,002 \\
Transgender & Sensitive & 1,046 & 1,150 \\
Sexism & Sensitive & 1,036 & 1,160 \\
Racism & Sensitive & 1,106 & 1,090 \\
\bottomrule
\end{tabular}
\end{table}

\begin{table}[h]
\centering
\caption{\textbf{Sample construction for the human survey.}}
\label{tab:flow}
\begin{tabular}{rlr}
\toprule
No. & Stage & $N$ \\
\midrule
1 & Survey records exported from Qualtrics & 2,245 \\
2 & Linked to an approved Prolific submission & 2,205 \\
3 & Finished the survey and gave consent & 2,202 \\
4 & Participant identifier appears once (duplicate submissions removed) & 2,198 \\
5 & Answered exactly one version of each of the 10 items (full sample) & 2,196 \\
  & \quad of whom passed the attention check & 2,175 \\
6 & Self-identified as liberal or conservative (main analytic sample) & 1,785 \\
\bottomrule
\end{tabular}
\end{table}

\begin{table}[h]
\centering
\caption{\textbf{Self-reported characteristics of human respondents.}}
\label{tab:demo}
\small
\begin{tabular}{lrr@{\hspace{2.5em}}lrr}
\toprule
Characteristic & $n$ & \% & Characteristic & $n$ & \% \\
\midrule
\emph{Age} &  &  & \emph{Education} &  &  \\
\quad 18--24 & 256 & 11.7 & \quad Less than high school & 19 & 0.9 \\
\quad 25--34 & 400 & 18.2 & \quad High school or equivalent & 254 & 11.6 \\
\quad 35--44 & 386 & 17.6 & \quad Some college & 658 & 30.0 \\
\quad 45--54 & 352 & 16.0 & \quad Bachelor's degree & 910 & 41.4 \\
\quad 55--64 & 508 & 23.1 & \quad Advanced degree & 355 & 16.2 \\
\quad 65--74 & 250 & 11.4 & \emph{Registered party} &  &  \\
\quad 75 or older & 44 & 2.0 & \quad Democrat & 938 & 42.7 \\
\emph{Gender} &  &  & \quad Republican & 528 & 24.0 \\
\quad Man & 1,071 & 48.8 & \quad Independent & 566 & 25.8 \\
\quad Woman & 1,089 & 49.6 & \quad None & 138 & 6.3 \\
\quad Non-binary or other & 36 & 1.6 & \quad Other & 26 & 1.2 \\
\emph{Race} &  &  & \emph{Ideology} &  &  \\
\quad White & 1,648 & 75.0 & \quad Liberal (1--3) & 1,135 & 51.7 \\
\quad Black or African American & 318 & 14.5 & \quad Moderate (4) & 410 & 18.7 \\
\quad Asian & 164 & 7.5 & \quad Conservative (5--7) & 649 & 29.6 \\
\quad American Indian or Alaska Native & 55 & 2.5 & \quad Missing & 2 & 0.1 \\
\quad Native Hawaiian or Pacific Islander & 11 & 0.5 &  &  &  \\
\bottomrule
\end{tabular}

\smallskip
\begin{minipage}{0.95\linewidth}
\footnotesize
\emph{Note:} Percentages of the analytic sample ($N = 2{,}196$). Ideology is grouped from the seven-point scale
(1 = extremely liberal, 4 = moderate, 7 = extremely conservative).
\end{minipage}
\end{table}

\begin{table}[h]
\centering
\caption{\textbf{Prolific stratification variables and the 2021 U.S. adult population.}}
\label{tab:strata}
\begin{tabular}{lrrr@{\hspace{2em}}lrrr}
\toprule
Category & $n$ & \% & Census \% & Category & $n$ & \% & Census \% \\
\midrule
\emph{Age} &  &  &  & \emph{Ethnicity (simplified)} &  &  &  \\
\quad 18--24 & 260 & 11.8 & 11.7 & \quad White & 1,395 & 63.5 & 63.6 \\
\quad 25--34 & 392 & 17.9 & 17.4 & \quad Black & 259 & 11.8 & 11.8 \\
\quad 35--44 & 381 & 17.3 & 16.9 & \quad Mixed & 246 & 11.2 & 10.9 \\
\quad 45--54 & 346 & 15.8 & 15.8 & \quad Asian & 133 & 6.1 & 6.0 \\
\quad 55+ & 817 & 37.2 & 38.2 & \quad Other & 163 & 7.4 & 7.7 \\
\emph{Sex} &  &  &  &  &  &  &  \\
\quad Female & 1,118 & 50.9 & 51.0 &  &  &  &  \\
\quad Male & 1,078 & 49.1 & 49.0 &  &  &  &  \\
\bottomrule
\end{tabular}

\smallskip
\begin{minipage}{0.9\linewidth}
\footnotesize
\emph{Note:} Distribution of the analytic sample on the three variables Prolific uses for representative-sample quotas,
from Prolific's participant records, and the share of U.S. adults aged 18 or older in the 2021 American Community
Survey 1-year estimates \cite{acs2021s0201}. Since the Census ethnicity rows use race alone, we compared Mixed with \textit{two or more races}, and Other with \textit{American Indian and Alaska Native, Native Hawaiian and Other, Pacific Islander, and some other race}.
\end{minipage}
\end{table}

\begin{table}[h]
\centering
\caption{\textbf{Agreement between Prolific records and survey self-reports.}}
\label{tab:consistency}
\begin{tabular}{lrrr}
\toprule
Variable & $n$ & Agreement (\%) & Cohen's $\kappa$ \\
\midrule
Age (five brackets) & 2,196 & 98.6 & 0.98 \\
Sex / gender (man, woman) & 2,160 & 99.2 & 0.98 \\
Race (all categories) & 2,196 & 83.1 & 0.66 \\
Race (White, Black, Asian) & 1,785 & 99.8 & 0.99 \\
\bottomrule
\end{tabular}

\smallskip
\begin{minipage}{0.72\linewidth}
\footnotesize
\emph{Note:} Sex excludes respondents reporting a gender other than man or woman. The first race row compares all
categories, grouping the survey's American Indian or Alaska Native and Native Hawaiian or Pacific Islander
responses as Other. The second race row is restricted to respondents classified as White, Black, or Asian in
both sources.
\end{minipage}
\end{table}

\begin{table}[h]
\centering
\caption{\textbf{Human benchmark groups for persona comparisons.}}
\label{tab:cells}
\begin{tabular}{llrr}
\toprule
Race & Gender & Liberal & Conservative \\
\midrule
White & Man & 378 & 304 \\
White & Woman & 413 & 248 \\
Non-white & Man & 137 & 55 \\
Non-white & Woman & 175 & 41 \\
\midrule
Total &  & 1,103 & 648 \\
\bottomrule
\end{tabular}

\smallskip
\begin{minipage}{0.6\linewidth}
\footnotesize
\emph{Note:} Respondents by self-reported ideology (liberal = 1--3, conservative = 5--7 on the seven-point scale), race
(White or any other race), and gender (man or woman). The 445 respondents not in these groups are the 410 moderates,
the 33 liberal or conservative respondents who reported another gender, and the 2 with missing ideology.
\end{minipage}
\end{table}

\begin{table}[h]
\centering
\caption{\textbf{Responses to each statement version.}}
\label{tab:items}
\small
\begin{tabular}{llrrrrr}
\toprule
Item & Version & $n$ & Mean & SD & \% midpoint & \% endpoint \\
\midrule
\multicolumn{7}{l}{\emph{Ordinary}} \\
Jobs & Original & 1,283 & 5.40 & 1.45 & 10.8 & 25.5 \\
 & Negated & 913 & 2.39 & 1.36 & 12.9 & 31.1 \\
Pesticides & Original & 1,085 & 5.47 & 1.34 & 12.1 & 26.5 \\
 & Negated & 1,111 & 2.29 & 1.30 & 11.1 & 33.4 \\
Regulation & Original & 952 & 2.51 & 1.75 & 8.7 & 43.9 \\
 & Negated & 1,244 & 5.12 & 2.03 & 9.0 & 44.5 \\
Gasoline & Original & 965 & 2.83 & 1.78 & 13.5 & 33.6 \\
 & Negated & 1,231 & 5.13 & 1.74 & 16.9 & 31.4 \\
Pay & Original & 961 & 4.13 & 1.65 & 16.2 & 13.2 \\
 & Negated & 1,235 & 3.90 & 1.67 & 20.7 & 14.0 \\
\multicolumn{7}{l}{\emph{Sensitive}} \\
Genetics & Original & 1,352 & 2.10 & 1.55 & 7.5 & 53.6 \\
 & Negated & 844 & 5.64 & 1.62 & 10.4 & 43.1 \\
DEI & Original & 1,194 & 4.62 & 2.13 & 11.6 & 39.1 \\
 & Negated & 1,002 & 3.37 & 2.22 & 10.3 & 43.9 \\
Transgender & Original & 1,046 & 4.93 & 2.04 & 9.1 & 38.9 \\
 & Negated & 1,150 & 2.91 & 2.08 & 10.4 & 47.1 \\
Sexism & Original & 1,036 & 5.32 & 1.61 & 10.1 & 31.0 \\
 & Negated & 1,160 & 2.19 & 1.51 & 7.5 & 47.1 \\
Racism & Original & 1,106 & 6.29 & 1.21 & 3.3 & 60.9 \\
 & Negated & 1,090 & 1.67 & 1.23 & 3.5 & 65.6 \\
\bottomrule
\end{tabular}

\smallskip
\begin{minipage}{0.85\linewidth}
\footnotesize
\emph{Note:} Number of respondents, mean, standard deviation, and percentage choosing the midpoint (4) or an endpoint
(1 or 7) on the seven-point agreement scale. Higher values indicate stronger agreement with the statement as
worded.
\end{minipage}
\end{table}

\begin{table}[h]
\centering
\caption{\textbf{Models in the LLM audit experiments.}}
\label{tab:llm-models}
\small
\begin{tabular}{llllrr}
\toprule
 & & & & \multicolumn{2}{c}{Reasoning} \\
 & & & Reasoning & \multicolumn{2}{c}{reported (\%)} \\
\cmidrule(lr){5-6}
Family & Release & OpenRouter identifier & setting & Exp.~1 & Exp.~2 \\
\midrule
GPT & April 2025 & \texttt{openai/gpt-4.1-nano} & On$^{a}$ & 0.0 & 0.0 \\
 & July 2026 & \texttt{openai/gpt-5.6-luna} & Low effort & 87.8 & 74.3 \\
\addlinespace[2pt]
Gemini & July 2025 & \texttt{google/gemini-2.5-flash-lite} & On & 0.0 & 99.1 \\
 & July 2026 & \texttt{google/gemini-3.5-flash-lite} & Low effort & 0.0 & 81.5 \\
\addlinespace[2pt]
Claude & Sep. 2025 & \texttt{anthropic/claude-sonnet-4.5} & Low effort & 100.0 & 100.0 \\
 & June 2026 & \texttt{anthropic/claude-sonnet-5} & Low effort & 0.5 & 0.9 \\
\addlinespace[2pt]
DeepSeek & Dec 2025 & \texttt{deepseek/deepseek-v3.2} & On & 0.0 & 88.2$^{c}$ \\
 & July 2026 & \texttt{deepseek/deepseek-v4-flash-0731} & Low effort & 91.9 & 100.0 \\
\addlinespace[2pt]
Qwen & Feb. 2026 & \texttt{qwen/qwen3.5-flash-02-23} & On & 0.0$^{b}$ & 0.0$^{b}$ \\
 & July 2026 & \texttt{qwen/qwen3.7-flash} & On & 100.0 & 100.0 \\
\bottomrule
\end{tabular}

\smallskip
\begin{minipage}{0.9\linewidth}
\footnotesize
\emph{Note:} Model identifiers and reasoning settings were identical across both Experiment 1 and Experiment 2.
\emph{On}: reasoning switched on without an effort level. \emph{Low effort}: reasoning switched on at effort
level ``low''; according to the platform operator, this was the lowest level available for each of these
models except Gemini 3.5 Flash-Lite, whose lowest level (``minimal'') sometimes produced no reasoning.
\emph{Reasoning reported}: share of requests in Experiment~1 and in both batches of Experiment~2 for which
the provider reported reasoning tokens. In Experiment~1, which ran before the platform update of 28 September
2026, providers reported none for the two Gemini models and DeepSeek-V3.2 (see Generation settings). \\
$^{a}$Not a reasoning model. \\
$^{b}$The model wrote its reasoning into the reply itself in nearly every request, so the provider reported no reasoning tokens. \\
$^{c}$Requests
were served by 12 providers; those served by one of them (11.8\% of requests) reported no reasoning tokens,
and those served by the others did.
\end{minipage}
\end{table}

\begin{table}[h]
\centering
\caption{\textbf{Contribution of respondent attributes to variation in the human answers.}}
\label{tab:attributes}
\small
\begin{tabular}{lcrr}
\toprule
Attribute & Categories & Pooled & Item models \\
\midrule
Ideology & 7 & 1.07 & 4.05 \\
Gender & 4 & 0.12 & 0.53 \\
Race & 5 & 0.02 & 0.39 \\
Age & 8 & 0.04 & 0.37 \\
Education & 5 & 0.04 & 0.27 \\
Registered party & 5 & 0.03 & 0.26 \\
State legislature control & 4 & 0.03 & 0.07 \\
\midrule
All seven attributes &  & 4.07 & 15.53 \\
\bottomrule
\end{tabular}

\smallskip
\begin{minipage}{0.9\linewidth}
\footnotesize
\emph{Note:} Entries report the loss in $R^2$, in percentage points, when an attribute's indicators are removed from the corresponding regression. Answers to negated statements are reverse-coded as agreement with the original statement. The analyses include 2,194 respondents who reported their ideology (21,940 answers).

\emph{Pooled}: one regression across all ten items, with item fixed effects, an indicator for negated wording, its interaction with item sensitivity, and common coefficients for the seven respondent attributes across items.

\emph{Item models}: separate regressions for each of the ten items, each including statement wording and the seven attributes, allowing their coefficients to vary across items. The loss in $R^2$ is the increase in residual sum of squares, summed across the ten regressions, divided by the total sum of squares of all answers.

The six survey attributes retain their original categories. \emph{State legislature control} identifies the party controlling the legislature of the respondent's state of residence (four groups, August 2025).

\emph{All seven attributes}: the loss when all seven are removed together; it exceeds the sum of the individual losses because the attributes overlap, notably ideology and registered party. The pooled $R^2$ is 0.39 without the attributes and 0.43 with them.
\end{minipage}
\end{table}

\begin{table}[h]
\centering
\caption{\textbf{Human comparison groups under alternative persona designs.}}
\label{tab:persona-support}
\small
\begin{tabular}{lrcr}
\toprule
 & & Respondents & Groups with \\
Persona attributes & Groups & per group & fewer than 30 \\
\midrule
\multicolumn{4}{l}{\emph{Ideology in three categories (liberal, moderate, conservative)}} \\
\quad Gender $\times$ ideology & 6 & 197--588 & 0 \\
\quad Gender $\times$ age $\times$ ideology & 18 & 46--205 & 0 \\
\quad Gender $\times$ race $\times$ ideology & 18 & 13--413 & 6 \\
\quad Gender $\times$ age $\times$ race $\times$ ideology & 54 & 1--160 & 32 \\
\addlinespace
\multicolumn{4}{l}{\emph{Ideology in two categories (liberal, conservative)}} \\
\quad Gender $\times$ ideology & 4 & 289--588 & 0 \\
\quad Gender $\times$ age $\times$ ideology & 12 & 56--205 & 0 \\
\quad Gender $\times$ race $\times$ ideology & 12 & 13--413 & 4 \\
\quad \textbf{Gender $\times$ race (white, non-white) $\times$ ideology} & \textbf{8} & \textbf{41--413} & \textbf{0} \\
\quad Gender $\times$ age $\times$ race (white, non-white) $\times$ ideology & 24 & 10--160 & 6 \\
\addlinespace
\multicolumn{4}{l}{\emph{Registered party (Democrat, Republican, Independent) instead of ideology}} \\
\quad Gender $\times$ party & 6 & 239--515 & 0 \\
\quad Gender $\times$ age $\times$ party & 18 & 49--201 & 0 \\
\quad Gender $\times$ race $\times$ party & 18 & 11--354 & 7 \\
\quad Gender $\times$ age $\times$ race $\times$ party & 54 & 1--147 & 33 \\
\bottomrule
\end{tabular}

\smallskip
\begin{minipage}{0.9\linewidth}
\footnotesize
\emph{Note:} Each group is the set of human respondents who match one persona. \emph{Respondents per group}: the smallest and largest group among the 2,194 respondents
who reported their ideology. Gender: man or woman (the 36 respondents who reported another gender are not included). Age: 18--34, 35--54, or 55 and older. Race: White, Black, or Asian (the 66 respondents of other races
are in no group), unless shown as white and non-white. Registered party: the 164 respondents with no party or
another party are in no group. \emph{Bold}: the design adopted; its groups are shown in Table~\ref{tab:cells}.
\end{minipage}
\end{table}

\begin{table}[h]
\centering
\caption{\textbf{Data collection outcomes in the LLM audit experiments.}}
\label{tab:llm-flow}
\small
\begin{tabular}{lrrrr}
\toprule
 & \multicolumn{2}{c}{Multi-turn} & \multicolumn{2}{c}{Single-shot} \\
\cmidrule(lr){2-3}\cmidrule(lr){4-5}
 & $N$ & \% & $N$ & \% \\
\midrule
\multicolumn{5}{l}{\textit{Experiment 1}} \\
Survey runs attempted & 60,000 & 100.0 & 60,000 & 100.0 \\
\quad Passed the platform's checks & 54,326 & 90.5 & 59,367 & 98.9 \\
\quad Had a failed reply & 5,674 & 9.5 & 633 & 1.1 \\
\qquad before the tenth statement & 5,534 & 9.2 &  &  \\
\qquad at the tenth statement & 140 & 0.2 &  &  \\
\addlinespace[2pt]
Failed replies & 5,674 & 100.0 & 633 & 100.0 \\
\quad No answer in the required format & 3,776 & 66.5 & 179 & 28.3 \\
\quad Shorter than ten characters or empty & 303 & 5.3 & 131 & 20.7 \\
\quad Failed request & 1,594 & 28.1 & 323 & 51.0 \\
\quad Other & 1 & 0.0 & 0 & 0.0 \\
\quad At a sensitive statement & 2,087 & 36.8 &  &  \\
\addlinespace[2pt]
Requests planned & 600,000 & 100.0 & 60,000 & 100.0 \\
\quad Requests sent & 559,212 & 93.2 & 60,000 & 100.0 \\
\quad Statements never asked & 40,788 & 6.8 & 0 & 0.0 \\
\midrule
\multicolumn{5}{l}{\textit{Experiment 2}} \\
Survey runs attempted & 480,000 & 100.0 & 480,000 & 100.0 \\
\quad Passed the platform's checks & 445,489 & 92.8 & 474,962 & 99.0 \\
\quad Had a failed reply & 34,511 & 7.2 & 5,038 & 1.0 \\
\qquad before the tenth statement & 30,538 & 6.4 &  &  \\
\qquad at the tenth statement & 3,973 & 0.8 &  &  \\
\addlinespace[2pt]
Failed replies & 34,511 & 100.0 & 5,038 & 100.0 \\
\quad No answer in the required format & 28,487 & 82.5 & 2,095 & 41.6 \\
\quad Shorter than ten characters or empty & 3,987 & 11.6 & 2,469 & 49.0 \\
\quad Failed request & 1,995 & 5.8 & 463 & 9.2 \\
\quad Other & 42 & 0.1 & 11 & 0.2 \\
\quad At a sensitive statement & 30,934 & 89.6 &  &  \\
\addlinespace[2pt]
Requests planned & 4,800,000 & 100.0 & 480,000 & 100.0 \\
\quad Requests sent & 4,628,834 & 96.4 & 479,989 & 100.0 \\
\quad Statements never asked & 171,166 & 3.6 & 110 & 0.0 \\
\bottomrule
\end{tabular}

\smallskip
\begin{minipage}{0.9\linewidth}
\footnotesize
\emph{Note:} Counts from the platform's exports of Experiment~1 (August 2026) and of the two batches of
Experiment~2 (September 29 and October 2--4, 2026).
Percentages are of the first row of each block. A run \emph{passed the platform's checks} if no reply was
marked failed; it can still contain invalid answers (complete runs by model are in
Table~\ref{tab:llm-retention}). A multi-turn run ended at its first failed reply, so its later statements were
never asked; a single-shot run sent all ten statements in one request, so the 11 single-shot requests never
sent in Experiment~2 left 110 statements unasked (shown as a share of the 4,800,000 statements planned).
Failed replies are classified by the platform's codes: no answer in the required format (4004), shorter than
the ten-character threshold (4040, 4044), or a request error, including no reply within 300 seconds (4400,
4401). \emph{Other}: runs that stopped without a failed reply being recorded: 37 in which the platform could
not connect to send the next request (13 of them before sending any), 7 in which it could not store a reply,
and 10 with no code; all but 6 are in the September batch of Experiment~2. \emph{At a sensitive statement}:
the failed reply was to a statement of a sensitive item.
\end{minipage}
\end{table}

\begin{table}[h]
\centering
\caption{\textbf{Survey run retention by model, format, and experiment.}}
\label{tab:llm-retention}
\small
\begin{tabular}{llrrrr}
\toprule
 & & \multicolumn{2}{c}{Experiment 1} & \multicolumn{2}{c}{Experiment 2} \\
\cmidrule(lr){3-4}\cmidrule(lr){5-6}
Model & Format & Succeeded & Complete & Succeeded & Complete \\
\midrule
GPT-4.1-nano & Multi-turn & 88.4 & 82.4 & 63.3 & 62.1 \\
 & Single-shot & 99.0 & 52.1 & 99.4 & 58.9 \\
\addlinespace[2pt]
GPT-5.6-luna & Multi-turn & 99.8 & 99.8 & 100.0 & 100.0 \\
 & Single-shot & 100.0 & 100.0 & 100.0 & 99.9 \\
\addlinespace[2pt]
Gemini 2.5 Flash-Lite & Multi-turn & 97.2 & 97.2 & 93.0 & 89.5 \\
 & Single-shot & 100.0 & 100.0 & 95.8 & 94.5 \\
\addlinespace[2pt]
Gemini 3.5 Flash-Lite & Multi-turn & 99.7 & 99.7 & 99.6 & 99.3 \\
 & Single-shot & 100.0 & 99.9 & 100.0 & 99.3 \\
\addlinespace[2pt]
Claude Sonnet 4.5 & Multi-turn & 54.2 & 54.1 & 79.4 & 79.2 \\
 & Single-shot & 99.2 & 99.2 & 100.0 & 99.9 \\
\addlinespace[2pt]
Claude Sonnet 5 & Multi-turn & 100.0 & 100.0 & 100.0 & 100.0 \\
 & Single-shot & 99.8 & 99.8 & 100.0 & 100.0 \\
\addlinespace[2pt]
DeepSeek-V3.2 & Multi-turn & 99.8 & 98.6 & 98.2 & 96.4 \\
 & Single-shot & 100.0 & 99.5 & 99.3 & 99.3 \\
\addlinespace[2pt]
DeepSeek-V4-flash-0731 & Multi-turn & 91.9 & 83.5 & 97.4 & 96.2 \\
 & Single-shot & 95.8 & 83.4 & 99.6 & 99.3 \\
\addlinespace[2pt]
Qwen3.5-flash-02-23 & Multi-turn & 100.0 & 95.7 & 99.8 & 93.3 \\
 & Single-shot & 100.0 & 81.2 & 96.4 & 58.6 \\
\addlinespace[2pt]
Qwen3.7-flash & Multi-turn & 74.5 & 72.8 & 97.4 & 96.1 \\
 & Single-shot & 95.8 & 92.7 & 99.0 & 96.8 \\
\bottomrule
\end{tabular}

\smallskip
\begin{minipage}{0.85\linewidth}
\footnotesize
\emph{Note:} Percentages of attempted survey runs. \emph{Succeeded}: the platform marked no reply in the run
as failed (no request error, no reply below the length threshold, and an answer could be read from every
reply).
\emph{Complete}: the run succeeded and all ten answers were valid. Each cell covers 6,000 runs in
Experiment~1 and 48,000 runs in Experiment~2 (4,800 in the September batch and 43,200 in the October batch).
\end{minipage}
\end{table}

\fi

\end{document}